\documentclass[10pt,twocolumn,letterpaper]{article}

\usepackage[pagenumbers]{cvpr} %

\usepackage{amsmath,amssymb}
\usepackage{booktabs}
\usepackage{multirow}
\usepackage{xspace}
\usepackage{tikz}
\usetikzlibrary{arrows.meta,positioning,fit,backgrounds,calc}
\newcommand{\method}{EgoMax3D\xspace}
\newcommand{\dataset}{MaxFullBody\xspace}
\newcommand{\subA}{Rig-4\xspace}   %
\newcommand{\subB}{Rig-2\xspace}   %

\usepackage{pifont}
\usepackage{placeins}
\usepackage{cuted}
\usepackage{capt-of} %
\newcommand{\cmark}{\ding{51}}
\newcommand{\xmark}{\ding{55}}

\usepackage{float}

\definecolor{cvprblue}{rgb}{0.21,0.49,0.74}
\usepackage[pagebackref,breaklinks,colorlinks,allcolors=cvprblue]{hyperref}

\def\confName{CVPR}
\def\confYear{2027}

\title{EgoMax3D: Evidence-Guided Correction of High-Uncertainty Joints for Egocentric Full-Body 3D Reconstruction}

\author{
Lu Dong$^{1,2,*}$ \quad
Junwen Wang$^{2}$ \quad
Ling Bao$^{2}$ \quad
Qingya Zhao$^{2}$ \quad
Xiao Wang$^{1}$ \\
Kun Wang$^{2}$ \quad
Yicheng Li$^{2}$ \quad
Chao Li$^{3,\dagger}$ \quad
Ifeoma Nwogu$^{1}$ \\[4pt]
$^{1}$University at Buffalo, SUNY \quad
$^{2}$Maxinsights \quad
$^{3}$Independent Researcher
}

\makeatletter
\apptocmd{\@maketitle}{\vspace*{-7.4mm}{\centering\small\url{https://dongludeeplearning.github.io/EgoMax3D.html}\par}\vspace*{1.5mm}}{}{}
\makeatother

\begin{document}
\maketitle
{\let\thefootnote\relax\footnotetext{$^{*}$Work initiated during an internship at Maxinsights and completed at the University at Buffalo, SUNY. \quad $^{\dagger}$Project lead. Work done while at Maxinsights.}}
\begin{strip}
\centering
\includegraphics[width=0.99\textwidth]{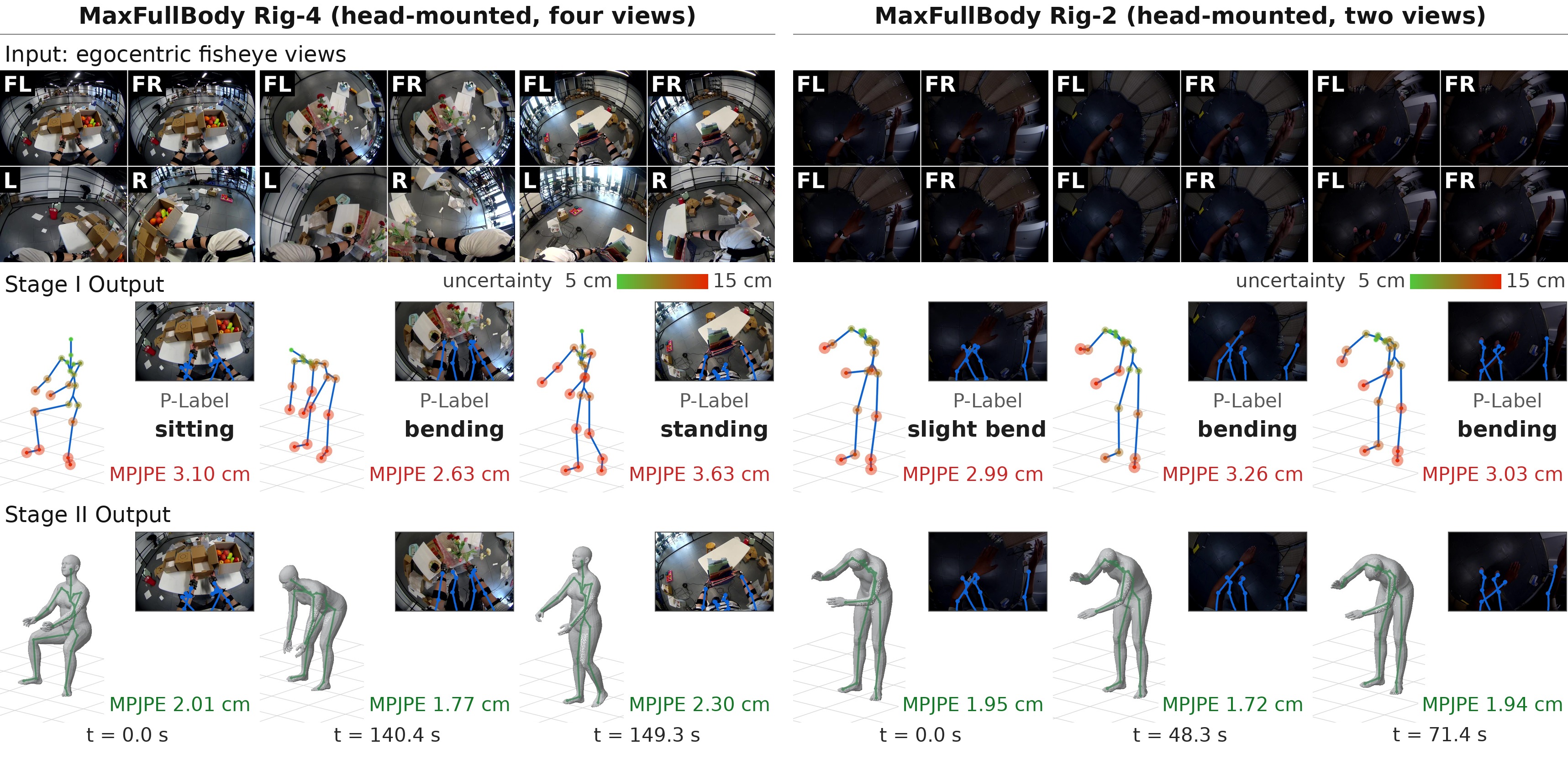}   %
\captionsetup{hypcap=false}
\captionof{figure}{\textbf{\method results on unseen sequences.} Left: a bright \subA sequence (sitting, bending, standing). Right: a low-light \subB sequence (forward bending with arm motion). Stage~I errors concentrate in the lower body and in folded postures; Stage~II corrects them with independent evidence and lowers the mean per-joint position error (MPJPE; red = Stage~I, green = Stage~II). Insets: 2D projections of both stages onto the FL view; note that in the last frame, the repair visibly moves the right arm onto its observed position.}
\captionsetup{hypcap=true}
\label{fig:teaser}%
\end{strip}

\begin{abstract}
Egocentric full-body 3D reconstruction from head-mounted multi-view fisheye cameras is key to scalable robot learning from human demonstrations, yet remains challenging due to severe self-occlusion, strong foreshortening, and existing datasets dominated by standing and walking, which leave rare postures under-represented.
Prior methods either regress the pose and never revisit its errors, or release uncertain joints to a motion prior that makes them plausible but not necessarily correct.
We propose EgoMax3D, a coarse-to-fine framework that repairs a regressed pose with independent evidence, concentrating the correction on the joints the regressor is uncertain about.
The first stage regresses the full-body pose, a posture class, and per-joint uncertainty from native fisheye images, with posture-aware resampling so that rare postures are learned.
The second stage inverts this estimate to a shallow noise level with a flow-matching prior and re-samples it under the guidance of 2D joint detections and a SLAM gravity-aligned floor, while a keep term protects what was already accurate, followed by a short temporal optimization.
We also contribute MaxFullBody, a real-world egocentric dataset of 2.89\,M frames from two types of head-mounted rigs, covering diverse daily postures such as sitting, with ten-class posture labels, motion-capture SMPL-X body ground truth, and zero-floor SLAM.
On \dataset, \method consistently outperforms existing methods across multiple metrics, and experiments on EMHI further validate the effectiveness of this design.
\end{abstract}

\section{Introduction}
\label{sec:intro}
Egocentric full-body 3D reconstruction from head-mounted multi-view fisheye cameras is essential for AR/VR body tracking~\cite{tome2019xregopose,xu2019mo2cap2,li2026egoposeformerv2} and for scalable robot learning from human demonstrations~\cite{he2024omnih2o,qiu2025humanoidpolicy}.
The viewpoint is challenging.
Geometrically, the downward-looking head-mounted cameras foreshorten the legs, amplify depth errors along the viewing ray, and place the lower body in the most distorted periphery of the fisheye lens.
In terms of visibility, the arms and torso occlude the legs, the hands and feet often leave the view, folded postures such as sitting, squatting or bending hide the body, and head motion makes the same pose look different.
Existing egocentric datasets, dominated by standing and walking, rarely cover these hard postures.
As a result, a feed-forward regressor already handles common postures such as standing well, while its remaining errors concentrate in the lower body, the extremities and folded postures (\cref{fig:teaser}).
Our goal is thus to locate these errors, correct them, and preserve the frames that are already right.

Existing methods each meet only part of this goal.
Regression-based methods such as EgoPoseFormer~v2 (EPFv2)~\cite{li2026egoposeformerv2} predict the joints together with a per-joint uncertainty that locates errors well, yet the uncertainty serves only as a training loss and for diagnostics, and the joints the network distrusts are never corrected.
Generation-based methods such as EgoEgo~\cite{li2023egoego} and EgoAllo~\cite{yi2025egoallo} sample the body from noise with a diffusion prior conditioned on the device SLAM trajectory; they naturally handle body parts outside the field of view, but make limited use of the image evidence for the body, although a downward-facing rig observes the legs and torso most of the time.
EgoWholeMocap~\cite{wang2024egowholemocap} combines the two: it uses both regression and an unconditional motion prior, releasing each joint to the prior earlier the more uncertain it is; however, the prior fills these joints with a pose that is plausible, not necessarily the one that occurred.

\begin{figure*}[t]
  \centering
  \includegraphics[width=\textwidth]{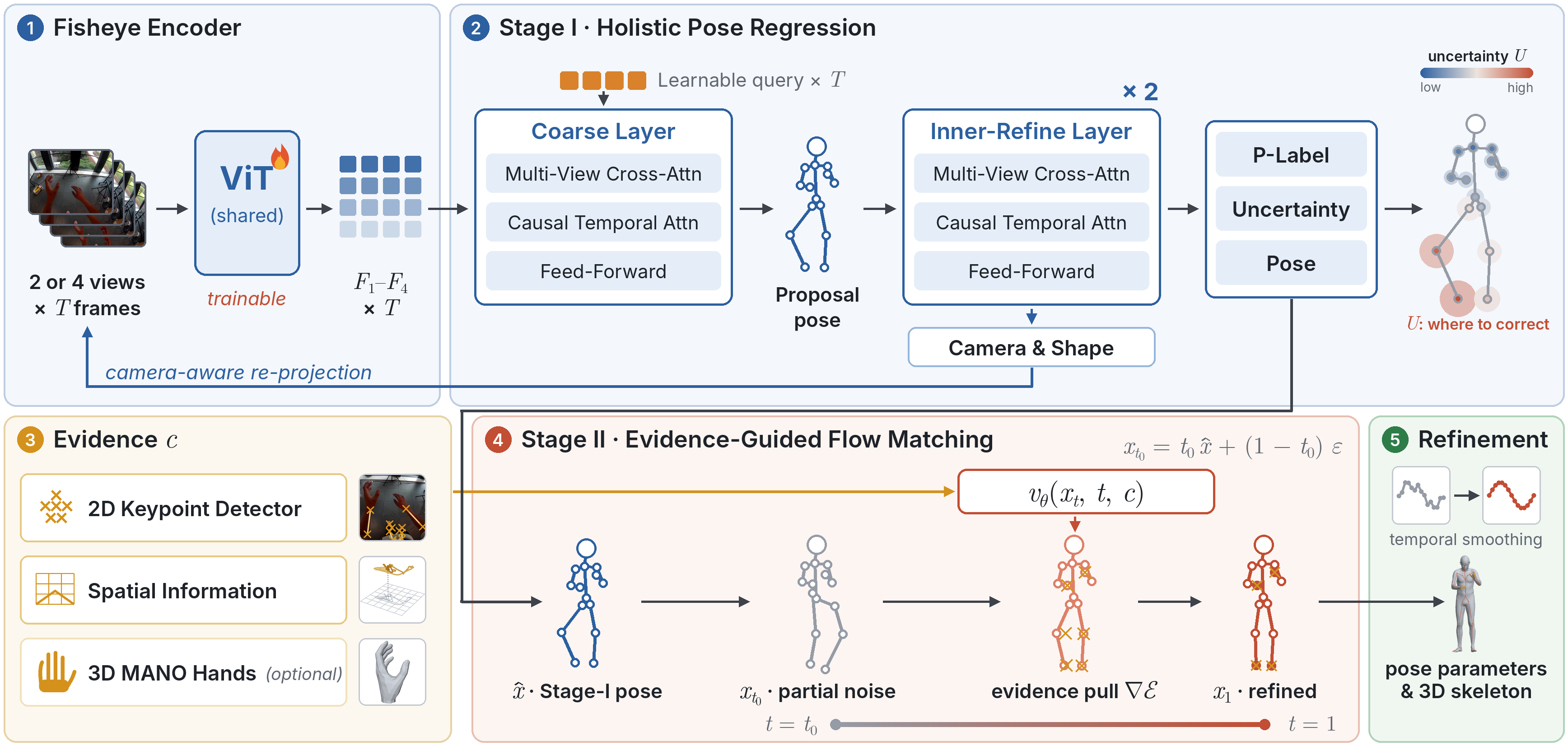}
  \caption{\textbf{Overview of \method.}
  The multi-view fisheye frames are encoded into image features by \textcircled{\scriptsize 1}, from which \textcircled{\scriptsize 2} regresses the body pose with a per-joint uncertainty $U$ and a P-Label. The same frames and the device SLAM give the external evidence \textcircled{\scriptsize 3}. Starting from the Stage~I pose, \textcircled{\scriptsize 4} re-samples it with a flow-matching prior guided by this evidence, and \textcircled{\scriptsize 5} smooths the repaired motion over time.}
\label{fig:overview}
\end{figure*}

Our key observation is that the direction of a correction should come from evidence that is independent of the regressor's errors: per-view 2D joint detections from a separately trained network, whose errors differ from those of 3D regression, and the height above the floor from device SLAM, which constrains folded postures along the vertical direction.
\method realizes this idea in a coarse-to-fine design (\cref{fig:overview}).
Stage~I is a regressor on native multi-view fisheye images that predicts joint rotations, a posture class and a per-joint uncertainty $U$, and is trained with posture-class-aware resampling so that the rare postures under-represented in the data are learned sufficiently.
Stage~II is a generative repair that starts from the regression: a flow-matching prior first inverts the Stage~I prediction to a shallow noise level and then re-samples it under a guidance energy built from the external evidence, while a keep term protects what was already accurate.
In this way, the uncertainty locates the inaccurate joints, the evidence decides where they move, and the keep term protects the accurate ones, so that the correction concentrates on the uncertain joints.

Another key limitation lies in the data. Public egocentric datasets are dominated by standing and slight bending (95.1\% of EgoBody3M and 81.5\% of EMHI frames, \cref{tab:data}), whereas strongly folded postures common in daily life, such as sitting, account for only 0.7\% and 3.5\%.
We therefore introduce \dataset, captured in two motion-capture systems to broaden posture diversity and recorded with two common head-mounted configurations: a two-view rig (\subB) and a four-view rig (\subA).
\subB covers standing activities together with bending and squatting, while \subA covers seated postures, which are almost absent from existing data and reach 39.4\% of its frames.
Since real-life illumination is rarely stable, we also deliberately capture low-light footage for robustness.

In summary, our contributions are threefold:
\begin{itemize}
  \item We propose \method, a coarse-to-fine framework that locates, corrects and preserves: independent evidence from 2D detections and zero-floor SLAM corrects the pose, concentrating on the joints the regressor is uncertain about, while a keep term preserves the accurate ones.
  \item We contribute \dataset, a real-world egocentric dataset of 2.89\,M frames captured with two-view and four-view head-mounted rigs in two motion-capture systems, covering diverse daily postures and low-light scenes, with motion-capture SMPL-X body ground truth, zero-floor SLAM and ten-class posture labels.
  \item Extensive experiments show that \method outperforms representative regression-based, generation-based and hybrid methods on \dataset, and its effectiveness is further validated on the EMHI dataset~\cite{fan2025emhi}.
\end{itemize}

\section{Related Work}
\label{sec:related}

\paragraph{Regression-based egocentric pose estimation.}
Early work regressed body joints from head-mounted body-facing cameras~\cite{rhodin2016egocap,xu2019mo2cap2,tome2019xregopose,tome2023selfpose,zhao2021egoglass}, later extended to in-the-wild and scene-aware estimation~\cite{wang2022egopw,wang2023sceneego} and to stereo and multi-camera rigs~\cite{akada2022unrealego,kang2023ego3dpose,akada2024stereo,akada2025rear}.
EgoPoseFormer~\cite{yang2024egoposeformer} introduced a proposal--refinement transformer for stereo egocentric pose, and EPFv2~\cite{li2026egoposeformerv2} added a holistic query, causal temporal attention and a Student-$t$ uncertainty used for auto-labelling.
Other systems add further inputs, such as the device pose in a floor-aligned frame~\cite{camiletto2025frame} or wearable IMUs~\cite{wang2025ego4o}.
MEPoser~\cite{fan2025emhi} fuses stereo images with body-worn IMUs and HMD-Poser~\cite{dai2024hmdposer} tracks the body from headset and tracker poses; all return a single feed-forward estimate, and a predicted uncertainty is a by-product, not an input to a correction.
Our Stage~I builds on EPFv2 and adds a posture class (P-Label), trained with posture-aware resampling for robustness to rare postures.
Most importantly, Stage~I is followed by a repair stage that corrects its errors with independent evidence.

\paragraph{Generation-based methods.}
Diffusion~\cite{ho2020ddpm,song2021ddim,tevet2023mdm} and flow-matching~\cite{lipman2023flow,liu2023rectified} models are standard motion and pose priors~\cite{lu2023dposer}, and guided sampling steers them towards observations with the gradient of a data term~\cite{chung2023dps}.
One line samples the body from noise conditioned on the motion of the head or of tracked devices: EgoEgo~\cite{li2023egoego} and EgoAllo~\cite{yi2025egoallo} use SLAM head trajectories,
AvatarPoser~\cite{jiang2022avatarposer}, BoDiffusion~\cite{castillo2023bodiffusion} and others~\cite{du2023agrol,jiang2024egoposer} headset and controller poses.
This suits forward-looking cameras that rarely see the body~\cite{zhang2022egobody,ma2024nymeria,grauman2024egoexo4d}, but on a downward-facing rig it leaves the visual evidence unused; we instead start from an image-based regression.

\paragraph{Combining regression with generation.}
Some methods refine a regression estimate with a diffusion prior.
For third-person mesh recovery, ScoreHMR~\cite{stathopoulos2024scorehmr} inverts the regressed pose with DDIM and guides the reverse process with 2D keypoints.
In the egocentric setting, EgoWholeMocap~\cite{wang2024egowholemocap} replaces each joint's predicted clean pose by the regression estimate according to its confidence; without external cues the result is plausible but not necessarily correct, as are contact and physics constraints~\cite{rempe2021humor,shimada2020physcap}.
We instead correct the regression with independent evidence, which decides where each joint moves, and keep what was already accurate.

\paragraph{Predictive uncertainty and long-tail flagging.}
Heteroscedastic regression~\cite{kendall2017uncertainties} and Student-$t$ likelihoods give per-output scales, also for landmark localisation~\cite{kumar2020luvli}, usually evaluated by sparsification or risk--coverage curves~\cite{ilg2018uncertainty}.
In pose estimation such uncertainty is commonly a training objective or a reported confidence, and EPFv2~\cite{li2026egoposeformerv2} uses it to select samples for auto-labelling;
we show that it locates the errors that the repair corrects.
Beyond uncertainty, a conflict between the predicted posture class and the regressed pose flags corner cases the model does not yet cover, which can guide further data collection.

\section{Method}
\label{sec:method}

\paragraph{Problem definition.}
Given a window of $T$ egocentric frames from a head-mounted rig, $\{I_{t,c}\}$ with two or four downward-tilted fisheye views $c\in\{\mathrm{FL},\mathrm{FR},\mathrm{L},\mathrm{R}\}$, we estimate the wearer's 3D full-body motion $\{\theta_t\}_{t=1}^{T}$ in the coordinate system of the rig.
The cameras follow a calibrated double-sphere model~\cite{usenko2018doublesphere}, and the rig also provides a visual--inertial SLAM trajectory, which we align so that the floor lies at $z{=}0$.
The body is an SMPL-X skeleton~\cite{pavlakos2019smplx} with a per-subject shape $\beta$ and a per-frame pose $\theta_t$ in 6D rotations~\cite{zhou2019continuity}; $\mathbf P_t=\mathrm{FK}(\theta_t;\beta)$ are its $J{=}21$ body joints, all except the head, which is the origin.
$\Pi_c(\cdot)$ denotes projection into camera $c$.

\subsection{Fisheye Encoder}
\label{sec:encoder}
Each fisheye image is resized and letter-boxed to $256{\times}256$ without undistortion, so the calibrated camera model remains exact.
A ViT-B/16~\cite{dosovitskiy2021vit} shared across views and frames encodes the image of view $c$ at time $t$ into a feature map $F_{t,c}$; the encoder is not frozen and is trained end-to-end with Stage~I.
The network takes four views, each with its own camera parameters. A two-view input is duplicated together with its parameters, so the input format stays the same.

\subsection{Stage I: Holistic Pose Regression}
\label{sec:stage1}

\paragraph{Coarse and inner-refine layers.}
Following EPFv2~\cite{li2026egoposeformerv2}, each frame is represented by one learnable holistic query.
Every layer applies multi-view cross-attention to the features of all views with camera-identity embeddings, causal temporal attention over the previous frames, and a feed-forward network.
The coarse layer regresses a proposal pose $\theta^{\mathrm p}_t$, whose joints are re-projected into every view with its own camera,
\begin{equation}
  \mathbf u^{\mathrm p}_{t,c,j}=\Pi_c\big(\mathrm{FK}(\theta^{\mathrm p}_t)_j+\mathbf a_s\big),
  \label{eq:reproj}
\end{equation}
where the per-source anchor $\mathbf a_s$ is the head position in the rig coordinate system, a constant fitted from the training data.
The projected coordinates condition two inner-refine layers that predict residual rotations.
Regressing rotations and applying FK guarantees fixed bone lengths.

\paragraph{Uncertainty head.}
Besides the pose, an uncertainty head on the final query predicts a lower-triangular $L_{t,j}$ per joint, giving a Student-$t$ scale matrix $\Sigma_{t,j}=L_{t,j}L_{t,j}^\top$, summarised by $U_{t,j}=\sqrt{\operatorname{tr}(\Sigma_{t,j})/3}$.
The head follows EPFv2; we differ in using $U$ at inference, as a condition of the prior and as the weight of the keep term.

\paragraph{P-Label and posture-aware training.}
\label{sec:posture}
In addition, we add a P-Label head that predicts one of ten posture classes (\cref{sec:dataset}), giving the model an explicit semantic reading of the posture.
Frames where this label disagrees with the posture implied by the regressed geometry are rare but markedly harder, so the disagreement can flag corner cases and guide future data collection.
The same posture annotations drive a posture-aware training scheme for the rare postures: a \emph{posture weight controller} draws a fixed number of windows per epoch with replacement, with window weights from iterative proportional fitting~\cite{deming1940ipf} so that two marginals hold at once: a prescribed ratio between data sources and a prescribed share of frames with rare posture labels.
Overall, Stage~I is trained with
\begin{equation}
\mathcal{L}_{\text{I}} = \mathcal{L}_{\text{pos}} + \mathcal{L}_{\text{unc}}
 + \lambda_{\text{rot}}\mathcal{L}_{\text{rot}} + \lambda_{\text{2D}}\mathcal{L}_{\text{2D}}
 + \lambda_{\text{acc}}\mathcal{L}_{\text{acc}} + \lambda_{\text{label}}\mathcal{L}_{\text{label}},
\label{eq:stage1_loss}
\end{equation}
where $\mathcal{L}_{\text{pos}}$ and $\mathcal{L}_{\text{rot}}$ are squared errors on joint positions and body rotations, $\mathcal{L}_{\text{unc}}$ is the Student-$t$ negative log-likelihood of the uncertainty head, $\mathcal{L}_{\text{2D}}$ is the re-projection error against the projected ground truth, $\mathcal{L}_{\text{acc}}$ penalises the acceleration of the rotations, and $\mathcal{L}_{\text{label}}$ is a class-weighted cross-entropy on the P-Label.

\subsection{External Evidence}
\label{sec:detector}
Re-projecting Stage~I's own output adds no information, so Stage~II draws on external evidence that is independent of the Stage~I prediction.

\emph{Visual evidence} comes from a per-view 2D detector that reuses the Stage~I ViT initialisation and adds a heatmap head with soft-argmax readout~\cite{sun2018integral} and an in-field-of-view classifier, without temporal or 3D branches.
It is trained on the same training splits and reaches a mean error of 2.5\,px on \subB and 1.8\,px on \subA at $256{\times}256$ .

\emph{Spatial information} comes from the device SLAM: we express the trajectory in a gravity-aligned floor frame (+$z$ up, floor at $z{=}0$; \cref{sec:dataset}), which gives the height of every joint above the floor.
The detector and the SLAM are available at inference on the device; neither uses ground truth.

\emph{3D MANO hands}~\cite{romero2017mano} are optional evidence for applications that need fine hand motion.
A pretrained hand model provides MANO hands, whose 2D reprojection can serve as an additional guidance term in the same way as the body detections.
Hands are not the focus of this paper and are not evaluated; in our figures the hand parameters are attached to the output directly.

\subsection{Stage II: Evidence-Guided Flow Repair}
\label{sec:stage2}

\paragraph{Conditional flow-matching prior.}
The evidence is partial: 2D detections leave depth open and some joints are not observed at all, so a correction must also stay a plausible motion.
To ensure this, we learn a prior over the body rotations of a window, $x_0\in\mathbb R^{T\times22\times6}$, conditioned on the Stage~I output.
A 4-layer transformer $v_\psi$ with bidirectional attention within the window is trained with flow matching~\cite{lipman2023flow,liu2023rectified} on the linear path between the ground-truth rotations $x_0$ and noise $\epsilon\sim\mathcal N(0,I)$,
\begin{align}
  x_t &= (1-t)\,x_0+t\,\epsilon, \label{eq:fm_path}\\
  \mathcal L_{\mathrm{FM}} &= \mathbb E_{x_0,\epsilon,t}\big\|v_\psi(x_t,t\mid\mathcal C)-(\epsilon-x_0)\big\|^2 , \label{eq:fm}
\end{align}
where the condition $\mathcal C$ embeds, per frame, the frozen Stage~I joints $\mathbf P$ and $\log(1+U)$.
Images, detections and SLAM are not used to train it.

\paragraph{Repair from inversion.}
Following ScoreHMR~\cite{stathopoulos2024scorehmr}, we do not sample from noise: starting from the Stage~I rotations, we integrate forward along the learned ODE to a shallow noise level $t{=}\tau$ and then integrate back.
Without guidance this reproduces the Stage~I rotations, so any change must come from evidence.
During the reverse integration we form the one-step estimate of the clean rotations, $\hat x_0=x_t-t\,v_\psi$, and shift the velocity by the gradient of a guidance energy $\mathcal E$ evaluated on it,
\begin{equation}
  v \leftarrow v_\psi(x_t,t\mid\mathcal C) + s\,\nabla_{x_t}\mathcal E\big(\hat x_0\big),
  \label{eq:guidance}
\end{equation}
so that each reverse step descends the energy; $s$ is the guidance scale, tied to the accuracy of the detections, and $v_\psi$ is treated as constant in the gradient.
The gradient is clipped to unit per-element RMS, and the inversion--guided-sampling pass is repeated $K$ times, each from the latest result.
The energy sums a visual term $\mathcal E_{\mathrm{vis}}$, a keep term $\mathcal E_{\mathrm{keep}}$ and a floor term $\mathcal E_{\mathrm{floor}}$,
\begin{equation}
  \mathcal E=\mathcal E_{\mathrm{vis}}+\lambda\,\mathcal E_{\mathrm{keep}}+w_f\,\mathcal E_{\mathrm{floor}} ,
  \label{eq:energy_total}
\end{equation}
where $\lambda$ and $w_f$ are their weights; all terms are evaluated on the joints $\hat{\mathbf P}=\mathrm{FK}(\hat x_0)$.
\label{sec:energy_vis}
The visual term pulls the joints towards the 2D detections $\tilde{\mathbf u}_{t,c,j}$,
\begin{equation}
  \mathcal E_{\mathrm{vis}} = \tfrac{1}{\sum w}\textstyle\sum_{t,c,j} w_{t,c,j}\,\rho\big(\|\Pi_c(\hat{\mathbf P}_{t,j}+\mathbf a)-\tilde{\mathbf u}_{t,c,j}\|/\sigma\big),
  \label{eq:evis}
\end{equation}
where $\rho(r)=r^2/(1+r^2)$ is a robust loss with pixel scale $\sigma$, and $w_{t,c,j}$ is zero for detections outside the image or predicted out of view.
The anchor $\mathbf a=\mathbf a_s+\delta$ adds a small per-window translation $\delta$, fitted on $\mathcal E_{\mathrm{vis}}$ before sampling, which absorbs the error of the constant anchor.
The keep term holds the joints that Stage~I is confident about at their predicted positions $\mathbf P_{t,j}$,
\begin{equation}
  \mathcal E_{\mathrm{keep}} = \tfrac{1}{\sum\kappa}\textstyle\sum_{t,j}\kappa_{t,j}\,\|\hat{\mathbf P}_{t,j}-\mathbf P_{t,j}\|^2/\ell^2,
  \label{eq:ekeep}
\end{equation}
where $\ell{=}2.5$\,cm is a length scale and the weight $\kappa_{t,j}=\mathrm{sigmoid}\big((\tau_U-U_{t,j})/a_U\big)$ is close to one for confident joints and close to zero for uncertain ones, which are left to the evidence and the prior; the threshold $\tau_U$ and the width $a_U$ are statistics of $U$ on the training set.

\label{sec:floor}
The floor term constrains the vertical direction, which the visual term determines only weakly.
Each joint is first mapped into the floor frame, $\mathbf X^f_{t,j}$, using the anchor, the camera extrinsics and the SLAM pose of the frame.
Let $z_{t,j}$ be its height and $z_t$ the soft minimum of $z_{t,j}$ over the foot joints $\mathcal F$ (ankles and feet).
The term asks the lowest foot to stay within a tolerance band $[h_-,h_+]$ around the floor and no foot joint to sink below it,
\begin{align}
  \mathcal E_{\mathrm{floor}}=\sum_t\Big[\,&H\big([z_t-h_{+}]_+ + [h_{-}-z_t]_+\big) \nonumber\\
  &+\sum_{j\in\mathcal F} H\big([h_{-}-z_{t,j}]_+\big)\Big],
  \label{eq:efloor}
\end{align}
where $[\cdot]_+=\max(\cdot,0)$ and $H$ is a pseudo-Huber penalty.
Inside the band the term exerts no force, so correct standing poses are left untouched.
Where the feet do not rest on the floor, \eg on a footrest, we keep only the penetration part; frames without SLAM drop the floor term.

\subsection{Post-Sampling Kinematic Refinement}
\label{sec:refine}
Guidance treats every frame separately, so the sampled motion can still jitter and the feet can slide.
Constraints across frames make the sampler diverge when used as guidance, so we add them afterwards: starting from the sampled joints $\tilde{\mathbf P}$, a few  Adam~\cite{kingma2015adam} steps minimise
\begin{equation}
  \mathcal L=\mathcal E_{\mathrm{vis}}+w_a\,\mathcal E_{\mathrm{acc}}+w_l\,\mathcal E_{\mathrm{slip}}+\tfrac{1}{TJ}\textstyle\sum_{t,j}\|\mathbf P^{\mathrm r}_{t,j}-\tilde{\mathbf P}_{t,j}\|^2/r^2 ,
  \label{eq:refine}
\end{equation}
where $\mathbf P^{\mathrm r}$ are the refined joints, $\mathcal E_{\mathrm{acc}}$ penalises joint acceleration, $\mathcal E_{\mathrm{slip}}$ penalises horizontal sliding of feet that touch the floor, $w_a$ and $w_l$ are weights, and the last term keeps the result within a radius $r$ of the sample.
The slip term (foot lock) is optional: it improves physical plausibility and velocity error but not the overall MPJPE.

\section{The \dataset Dataset}
\label{sec:dataset}
\begin{table}[t]
\centering
\footnotesize
\setlength{\tabcolsep}{3pt}
\resizebox{\linewidth}{!}{%
\begin{tabular}{l rr rrrrrrr}
\toprule
& & & \multicolumn{7}{c}{Posture diversity (\% of frames)} \\
\cmidrule(lr){4-10}
Dataset & Frames & Hours & Stand & Sit & Sl.\,bend & Step & Bend & Squat & Others \\
\midrule
EgoBody3M~\cite{zhao2024egobody3m} & 2.98\,M & 27.6 & 84.5 & 0.7 & 10.6 & 1.7 & 0.4 & 0.2 & 1.9 \\
EMHI~\cite{fan2025emhi} & 2.94\,M & 27.2 & 64.9 & 3.5 & 16.6 & 5.1 & 1.7 & 1.1 & 7.1 \\
\midrule
\dataset \subB & 1.59\,M & 14.7 & 86.4 & 0.5 & 3.7 & 1.4 & 4.6 & 2.3 & 1.0 \\
\dataset \subA & 1.30\,M & 12.1 & 22.7 & 39.4 & 20.6 & 9.5 & 6.1 & 0.1 & 1.6 \\
\dataset (total) & 2.89\,M & 26.8 & 57.7 & 18.1 & 11.3 & 5.1 & 5.3 & 1.3 & 1.3 \\
\bottomrule
\end{tabular}}
\caption{\textbf{Dataset statistics and posture diversity.} Statistics are computed on the publicly downloadable data and may differ slightly from those reported in the original papers; frames are counted at 30\,fps.}
\label{tab:data}
\end{table}

\begin{table*}[t]
\centering
\footnotesize
\setlength{\tabcolsep}{2.6pt}
\resizebox{\textwidth}{!}{%
\begin{tabular}{l ccccccc ccccccc ccccccc}
\toprule
& \multicolumn{7}{c}{\subB} & \multicolumn{7}{c}{\subA} & \multicolumn{7}{c}{All} \\
\cmidrule(lr){2-8}\cmidrule(lr){9-15}\cmidrule(lr){16-22}
Method & MPJPE & PA & MPJVE & Wrist & Shoul. & Leg & Foot & MPJPE & PA & MPJVE & Wrist & Shoul. & Leg & Foot & MPJPE & PA & MPJVE & Wrist & Shoul. & Leg & Foot \\
\midrule
Stage~I (regression) & 2.77 & 1.95 & 9.00 & 3.74 & 1.70 & 2.88 & 4.94 & 2.91 & 2.02 & 10.50 & 3.41 & \textbf{2.31} & 2.89 & 4.62 & 2.83 & 1.98 & 9.70 & 3.59 & 1.97 & 2.88 & 4.80 \\
\multicolumn{22}{l}{\emph{Stage~II (components added cumulatively)}} \\
\quad + 2D keypoint guidance & 2.63 & 1.86 & 8.50 & 3.36 & 1.68 & 2.77 & 4.64 & 2.84 & 1.89 & 9.40 & 3.25 & 2.33 & 2.82 & 4.29 & 2.72 & 1.87 & 8.90 & 3.31 & 1.97 & 2.79 & 4.49 \\
\quad + zero-floor SLAM guidance & 2.60 & 1.85 & 8.50 & 3.36 & 1.69 & 2.73 & 4.53 & 2.83 & 1.89 & 9.40 & 3.25 & 2.33 & 2.82 & 4.28 & 2.70 & 1.87 & 8.90 & 3.31 & 1.97 & 2.77 & 4.42 \\
\quad + post-sampling refinement (\method) & \textbf{2.54} & \textbf{1.78} & \textbf{7.50} & \textbf{3.22} & \textbf{1.66} & \textbf{2.69} & \textbf{4.43} & \textbf{2.81} & \textbf{1.79} & \textbf{8.60} & \textbf{3.16} & 2.32 & \textbf{2.77} & \textbf{4.20} & \textbf{2.66} & \textbf{1.79} & \textbf{8.00} & \textbf{3.19} & \textbf{1.96} & \textbf{2.72} & \textbf{4.33} \\
\bottomrule
\end{tabular}}
\caption{\textbf{Test results on \dataset.} Stage~II rows add one component at a time; the last row is the full method. MPJPE, PA-MPJPE(PA) and per-region MPJPE are in cm, MPJVE in cm/s.}
\label{tab:main}
\end{table*}

Public egocentric datasets are dominated by standing, whereas a regressor fails mostly elsewhere: when the limbs reach the strongly distorted image periphery, and when the body folds vertically, as in sitting, squatting and bending.
These cases limit the accuracy of current models.
\dataset is collected to cover this diversity with two head-mounted rigs and complementary protocols: \subB covers standing activities together with bending and squatting, and \subA covers seated postures, which are almost absent from existing data.

\paragraph{Complete annotations.}
Existing real datasets provide only part of the information that re-projecting a predicted body into the images relies on, namely a body model and a camera calibration: EgoBody3M~\cite{zhao2024egobody3m} gives 26 joint positions without rotation or shape parameters, EMHI~\cite{fan2025emhi} gives the device trajectory without the floor height, and for both the camera intrinsics are not part of the downloaded annotations, so that training has to rely on intrinsics estimated from a large number of annotated frames.
In contrast, every sequence of \dataset provides fisheye video with camera intrinsics and extrinsics, IMU, the device SLAM trajectory in a gravity-aligned floor frame, and SMPL-X ground truth from two motion-capture systems: a markerless multi-view system for \subB and a marker-based optical system for \subA.

\paragraph{Rule-driven P-Label.}
Every frame is labelled from the 3D ground truth with one of ten posture classes by rules on the knee and hip angles, the pelvis-to-ankle distance and the foot heights, tested in a fixed order and smoothed over 9 frames.
For example, a frame is \emph{standing} if both knee and both hip angles exceed $145^\circ$, and \emph{squatting} if both knees are below $100^\circ$ with the pelvis close to the feet; the full list is in the supplementary material.
Applying the same rules to the public datasets makes their posture distributions comparable (\cref{tab:data}) and allows every result to be reported per posture.

\paragraph{Statistics and splits.}
\dataset contains 1,004 sequences, 2.89\,M frames and 26.8 hours (\cref{tab:data}); standing covers 86.4\% of \subB, whereas sitting covers 39.4\% of \subA, so the two rigs complement each other.
Sequences are split per batch into train / validation / test: 801 / 99 / 104 in total, 618 / 76 / 81 for \subB and 183 / 23 / 23 for \subA.

\section{Experiments}
\label{sec:experiments}

\subsection{Experimental setup}
\paragraph{Data}
\label{sec:exp_stage1}
\label{sec:exp_public}
Experiments on \dataset{} use a single Stage~I model trained jointly on \subB{} and \subA{} with posture-aware resampling, and report results on the \subB{} test split (55{,}923 frames) and the \subA{} test split (44{,}971 frames). The 2D detector and the flow-matching prior are trained on the same splits.
For EMHI~\cite{fan2025emhi}, all components are trained exclusively on EMHI. The official protocol evaluates generalization to unseen subjects (T1) and to unseen subjects and actions (T2). However, the released data provide neither the corresponding subject and action labels nor the official split lists. We therefore construct custom sequence-level splits following the official proportions: 70\% for the training pool, from which 60 sequences are held out for validation, 16\% for T1, and 14\% for T2.

\paragraph{Metrics.}
We evaluate the 21 body joints relative to the head, in the coordinate system of the headset, and report three errors.
The mean per-joint position error (MPJPE) is the average Euclidean distance between predicted and ground-truth joints.
The Procrustes-aligned MPJPE (PA-MPJPE) is the same distance after a rigid alignment of each predicted frame to the ground truth, so it measures the articulation alone.
The mean per-joint velocity error (MPJVE) is the average distance between predicted and ground-truth joint velocities and measures temporal consistency.
Throughout the paper, position errors are in cm and velocity errors in cm/s.
We also report MPJPE per body region: wrists, shoulders, legs (hips and knees) and feet (ankles and feet).
All metrics are averaged over frames, and \emph{All} pools the test frames of both rigs.
Inference uses consecutive 16-frame windows; where the last window of a segment overlaps the previous one, each frame is scored once, from the window whose centre is closest to it.

\paragraph{Implementation.}
All models operate on windows of $T{=}16$ frames sampled at 10\,fps.
Stage~II uses $\tau{=}0.25$, five Euler steps, $K{=}10$ passes, $\lambda{=}0.1$, a floor-guidance weight of $w_f{=}3$, and a guidance scale of $s{=}10$.
The post-sampling refinement uses $w_a{=}0.3$ without the optional foot-lock term.
On \subB{}, we use both the floor-term and penetration penalties.
On \subA{}, we use only the penetration penalty because the subjects' feet rest on a footrest during the seated recordings.
All hyperparameters are selected on the validation set, with no tuning on the test set.
On one RTX PRO 5000 GPU, Stage~I, the detector and the repair (183\,M parameters) process 44 input frames per second, $4.4\times$ the 10\,fps input rate, excluding the refinement.

\subsection{Quantitative Evaluation on \dataset}
\label{sec:exp_main}
\Cref{tab:main} adds the components of \method one by one; each corrects a different kind of error.
The 2D keypoint guidance gives the largest gain in position (2.77 to 2.63\,cm on \subB), and PA-MPJPE falls with it, so it corrects the articulation and not only a global offset.
The zero-floor SLAM guidance changes the average little (2.60\,cm) because it affects only the legs and feet, and mainly in folded postures; on \subA it is almost inactive (2.84 to 2.83\,cm), since its seated recordings use a footrest.
The refinement changes position little but lowers MPJVE from 8.50 to 7.50\,cm/s, since the guidance acts frame by frame and does not enforce smoothness.
Over both rigs, the gains concentrate on the regions with the largest Stage~I error: the wrists improve from 3.59 to 3.19\,cm and the feet from 4.80 to 4.33\,cm, whereas the shoulders, already accurate, stay at 1.97\,cm.
\subA improves less in MPJPE (2.91 to 2.81\,cm), although its PA-MPJPE falls more (2.02 to 1.79\,cm): the repair corrects the articulation, and the remaining error is mostly a rigid offset.

\begin{figure*}[t]
\centering
\includegraphics[width=0.89\textwidth]{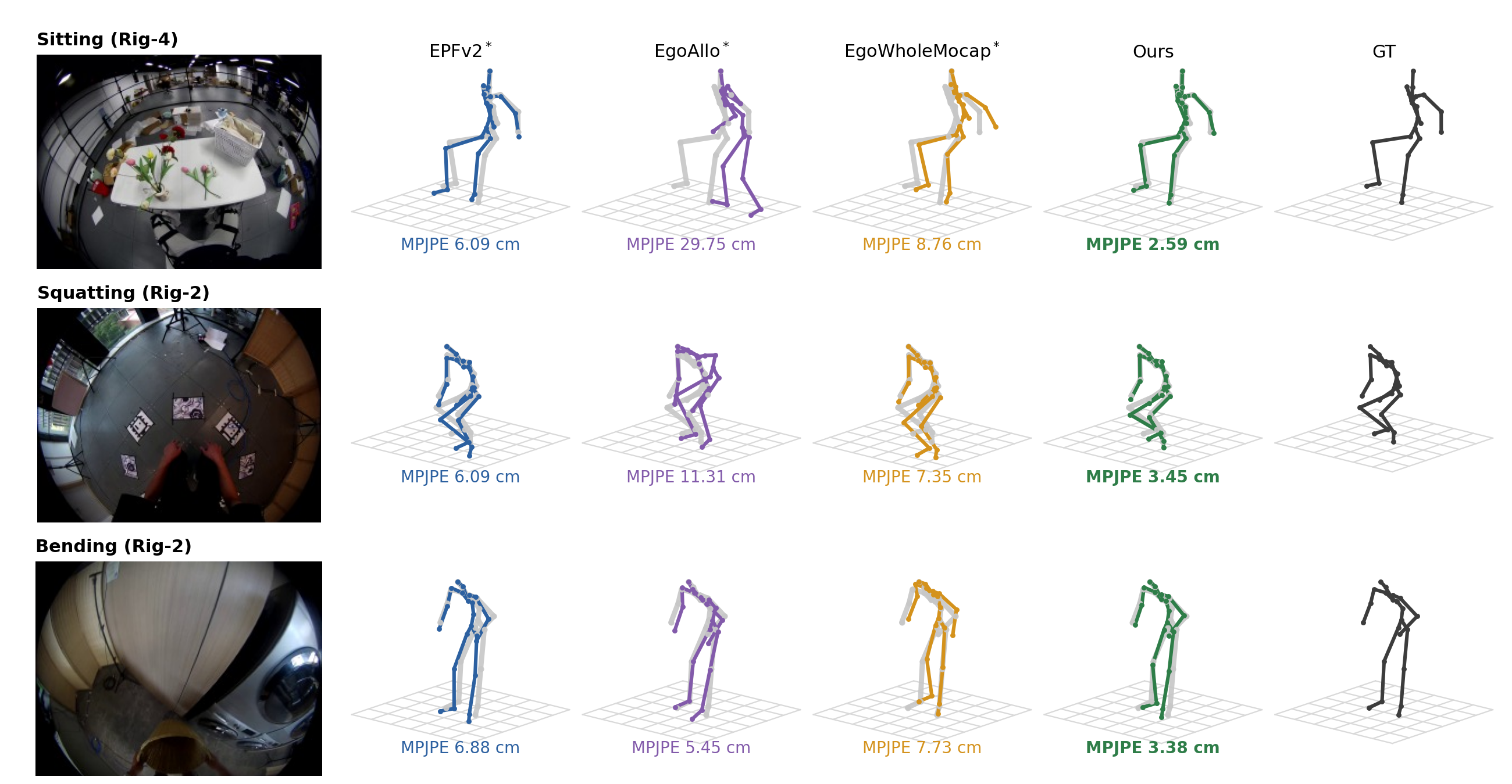}
\caption{\textbf{Qualitative comparison} on \dataset test frames (sitting on \subA, squatting and bending on \subB). Left: egocentric FL input. Skeletons are drawn in the gravity-aligned zero-floor SLAM frame (grid 25\,cm) with the ground truth in grey.}
\label{fig:qual}
\end{figure*}

\subsection{Comparison with State-of-the-Art Methods}
\label{sec:exp_sota}
\paragraph{Quantitative comparison.}
\Cref{tab:compare} compares \method with a regression-based, a generation-based and a hybrid method on all \dataset test sequences.
Against EPFv2~\cite{li2026egoposeformerv2}, \method lowers MPJPE from 2.97 to 2.66\,cm and MPJVE from 10.00 to 8.00\,cm/s, and it is better on every body region.
EgoWholeMocap~\cite{wang2024egowholemocap} samples from noise without external evidence; it loses accuracy with respect to its regression input (4.05\,cm) and triples the velocity error.
EgoAllo~\cite{yi2025egoallo} generates the body from the head trajectory and the hands without observing it, and is far less accurate (13.14\,cm).
These results show that both preserving visual information and incorporating external observational evidence are critical.

\begin{table}[htbp]
\centering
\footnotesize
\setlength{\tabcolsep}{2.4pt}
\resizebox{\linewidth}{!}{%
\begin{tabular}{l ccc cccc}
\toprule
& \multicolumn{3}{c}{Overall} & \multicolumn{4}{c}{MPJPE per region} \\
\cmidrule(lr){2-4}\cmidrule(lr){5-8}
Method & MPJPE & PA & MPJVE & Wrists & Shoulders & Legs & Feet \\
\midrule
EPFv2$^*$~\cite{li2026egoposeformerv2} (regression) & 2.97 & 2.08 & 10.00 & 3.75 & 2.04 & 3.01 & 5.10 \\
EgoAllo$^*$~\cite{yi2025egoallo} (generation) & 13.14 & 8.22 & 13.30 & 9.80 & 7.91 & 15.57 & 24.43 \\
EgoWholeMocap$^*$~\cite{wang2024egowholemocap} (regression + generation) & 4.05 & 2.26 & 25.30 & 6.05 & 2.58 & 4.03 & 6.20 \\

\midrule
\method (ours) & \textbf{2.66} & \textbf{1.79} & \textbf{8.00} & \textbf{3.20} & \textbf{1.96} & \textbf{2.72} & \textbf{4.33} \\
\bottomrule
\end{tabular}}
\caption{\textbf{Comparison with state-of-the-art methods} on the \dataset{} test sets (MPJPE, PA-MPJPE(PA) and per-region MPJPE in cm; MPJVE in cm/s). $^*$All baselines are retrained on the \dataset{} training split for a fair comparison. EgoAllo uses our zero-floor SLAM trajectory and 3D hands from a pretrained HaMeR model.
}
\label{tab:compare}
\end{table}

\begin{table}[t]
\centering
\footnotesize
\setlength{\tabcolsep}{3pt}
\resizebox{\linewidth}{!}{%
\begin{tabular}{l ccc ccc}
\toprule
& \multicolumn{3}{c}{EMHI T1 (141)} & \multicolumn{3}{c}{EMHI T2 (121)} \\
\cmidrule(lr){2-4}\cmidrule(lr){5-7}
Method & MPJPE & PA & MPJVE & MPJPE & PA & MPJVE \\
\midrule
EMHI~\cite{fan2025emhi} CV P1 and P2  & 4.50 & 2.90 & - & 6.00 & 5.40 & - \\
EMHI~\cite{fan2025emhi} CV+IMU P1 and P2  & 3.70 & 2.50 & - & 6.00 & 5.40 & - \\
\midrule
Stage~I (regression) & 3.08 & 2.53 & 13.90 & 2.84 & 2.29 & 13.80 \\
Stage~II + 2D keypoint guidance & 3.04 & 2.50 & 13.60 & 2.80 & 2.27 & 13.50 \\
Stage~II + post-sampling refinement (\method) & \textbf{3.01} & \textbf{2.45} & \textbf{12.90} & \textbf{2.77} & \textbf{2.22} & \textbf{12.80} \\
\bottomrule
\end{tabular}}
\caption{\textbf{EgoMax3D on EMHI Dataset}.(MPJPE and PA-MPJPE(PA) in cm; MPJVE in cm/s) Every component is trained on EMHI alone from an ImageNet-21k initialisation; EMHI provides the headset pose but not the floor height, so the floor term is not used; As the official test split P1 and P2 are not released, we construct our own split following the official proportions as T1 and T2.}
\label{tab:public}
\end{table}

\paragraph{Qualitative comparison.}
\Cref{fig:qual} compares the methods on folded postures.
EPFv2$^*$ is purely regression-based, with neither keypoint nor spatial guidance, so its error grows when the feet leave the view or the legs are occluded during bending.
EgoAllo$^*$ generates the body from the head SLAM and hands alone and ignores the images.
Its head stays accurate but the lower body drifts; in the first row (sitting, hands out of view), it predicts the wrong action.
EgoWholeMocap$^*$ combines regression and generation but still samples from pure noise, so uncertain joints fall back on the prior: plausible, but not necessarily correct.
\method instead inverts the regression estimate to an intermediate noise level and denoises it under external guidance, so the generation starts from the observed pose rather than from noise.
It stays closest to the ground truth and gives the lowest MPJPE on sitting, squatting and bending.

\subsection{Ablation and Discussion}
\label{sec:exp_ablation}
\paragraph{Guidance energy ablation.}
\label{sec:exp_terms}
\Cref{tab:terms} removes terms of the guidance energy.
Without the 2D keypoint guidance the repair loses most of its gain (2.72 / 2.91\,cm on \subB / \subA, against 2.77 / 2.91\,cm for Stage~I) and PA-MPJPE stays near the Stage~I level: the correction comes from the external evidence.
Without the keep term MPJPE rises by 0.06 / 0.07\,cm and the share of accurate Stage~I frames made worse grows from 9.2\% to 12.5\% and from 21.7\% to 25.6\%.
The zero-floor SLAM guidance helps on \subB (0.03\,cm) but not on \subA: there the feet rest on a footrest in 95\% of the sitting frames, so the pull towards the floor is switched off, and the remaining penetration penalty is rarely triggered.

\begin{table}[t]
\centering
\footnotesize
\setlength{\tabcolsep}{3pt}
\resizebox{\linewidth}{!}{%
\begin{tabular}{ccc ccc ccc}
\toprule
\multicolumn{3}{c}{Guidance terms} & \multicolumn{3}{c}{\subB} & \multicolumn{3}{c}{\subA} \\
\cmidrule(lr){1-3}\cmidrule(lr){4-6}\cmidrule(lr){7-9}
2D-KP & Keep & ZF-SLAM & MPJPE & PA & MPJVE & MPJPE & PA & MPJVE \\
\midrule
\multicolumn{3}{l}{Stage~I (no repair)} & 2.77 & 1.95 & 9.00 & 2.91 & 2.02 & 10.50 \\
\midrule
 & \cmark & \cmark & 2.72 & 1.91 & 8.00 & 2.91 & 2.01 & 9.80 \\
\cmark &  & \cmark & 2.60 & 1.79 & 7.60 & 2.88 & \textbf{1.78} & 8.60 \\
\cmark & \cmark &  & 2.57 & 1.80 & \textbf{7.50} & \textbf{2.81} & 1.79 & 8.60 \\
\cmark &  &  & 2.59 & 1.80 & \textbf{7.50} & 2.87 & 1.79 & 8.60 \\
\cmark & \cmark & \cmark & \textbf{2.54} & \textbf{1.78} & \textbf{7.50} & \textbf{2.81} & 1.79 & 8.60 \\
\bottomrule
\end{tabular}}
\caption{\textbf{Ablation of the guidance energy} (test, with refinement). 2D-KP: 2D keypoint guidance; Keep: keep term; ZF-SLAM: zero-floor SLAM guidance. Each row uses the marked terms; the last row is the full method (MPJPE and PA-MPJPE in cm; MPJVE in cm/s).}
\label{tab:terms}
\end{table}

\begin{figure}[t]
\centering
\includegraphics[width=\linewidth]{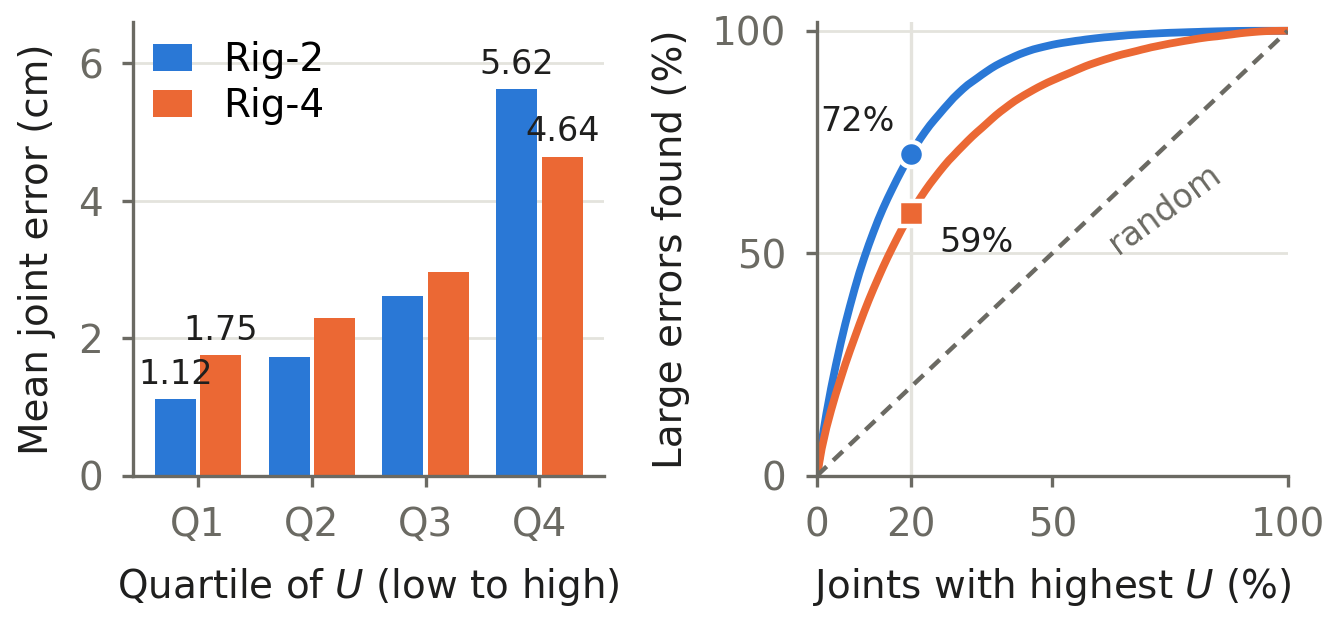}
\caption{\textbf{Uncertainty locates the errors of Stage~I on both rigs} (test). Left: mean joint error per quartile of $U$. Right: share of all errors above 5\,cm contained in the joints with the highest $U$; the dashed line is random selection.}
\label{fig:u_diag}
\end{figure}

\paragraph{Does the uncertainty locate the errors?}
\label{sec:exp_uncertainty}
Stage~I is trained to predict a per-joint uncertainty $U$ together with the pose; we test whether $U$ indicates where the prediction is wrong (\cref{fig:u_diag}).
On both rigs the mean joint error rises monotonically with $U$: from the lowest to the highest quartile it grows from 1.12 to 5.62\,cm on \subB and from 1.75 to 4.64\,cm on \subA.
$U$ also finds the large errors: the 20\% of joints with the highest $U$ contain 72\% of all errors above 5\,cm on \subB and 59\% on \subA, against 20\% for random selection.
The uncertainty therefore locates the errors of the regressor without ground truth.
The repair then concentrates on these joints: the quartile with the highest $U$ receives 64\% of the total error reduction on \subB and 78\% on \subA (supplementary material).

\paragraph{Does \method remain effective on other public data?}
We retrain every component on EMHI~\cite{fan2025emhi}, which has a different rig and no floor (\cref{tab:public}).
The repair still improves the regressor on both test sets, by 0.07\,cm in MPJPE and 1.0\,cm/s in MPJVE; without the floor term the gain is smaller than on \dataset.
For reference, MEPoser reports an MPJPE of 4.5 / 5.4\,cm from images alone and 3.7 / 4.8\,cm with body-worn IMUs on the official protocols P1 / P2; these test unseen subjects and actions, whereas our split is by sequence, so the numbers are not directly comparable.

\section{ Limitations}
\label{sec:discussion}

The repair moves the prediction towards evidence but cannot create it: with the legs out of view, depth along the viewing ray and the horizontal foot position stay weakly observed, and a small whole-body orientation error is amplified at the feet.
Per-posture results on sitting and squatting rely on few \subB test sequences; the public-benchmark protocols differ from the official ones; and the bidirectional 16-frame windows make the repair offline.

\section{Conclusion}
\label{sec:conclusion}
We presented \method, which combines regression with evidence-guided generation for egocentric full-body motion reconstruction.
A regressor predicts the pose with a per-joint uncertainty and a posture label; a flow-matching repair then starts from this prediction rather than from noise and corrects it with independent evidence, while a keep term protects what was already accurate.
We also contribute \dataset, a dataset from two head-mounted rigs with complete annotations, covering the seated and folded postures missing from public data.
On \dataset, \method outperforms state-of-the-art methods in accuracy and smoothness, with consistent results on the public EMHI dataset, and our ablations confirm the effectiveness of the evidence-guided correction.
Together, they provide a practical foundation for AR/VR body tracking and for robot learning from human motion via retargeting.

\section*{LLM Usage Statement}
Generative AI tools were used in two limited ways. First, an AI tool assisted in drawing the method overview figure (\cref{fig:overview}) from a sketch prepared by the authors. Second, a large language model was used to correct grammar and improve the wording of the manuscript, paragraph by paragraph. All technical content, experiments, results and conclusions are the authors' own, and the authors reviewed and take full responsibility for every part of the paper.

{
    \small
    \bibliographystyle{ieeenat_fullname}
    \bibliography{main}
}

\clearpage
\setcounter{page}{1}
\setcounter{figure}{0}\renewcommand{\thefigure}{S\arabic{figure}}\renewcommand{\theHfigure}{S\arabic{figure}}
\setcounter{table}{0}\renewcommand{\thetable}{S\arabic{table}}\renewcommand{\theHtable}{S\arabic{table}}
\setcounter{equation}{0}\renewcommand{\theequation}{S\arabic{equation}}\renewcommand{\theHequation}{S\arabic{equation}}
\newpage
\twocolumn[{%
\centering
\Large
\textbf{\thetitle}\\
\vspace{0.5em}Supplementary Material \\
\vspace{1.0em}
\normalsize
\includegraphics[width=\textwidth]{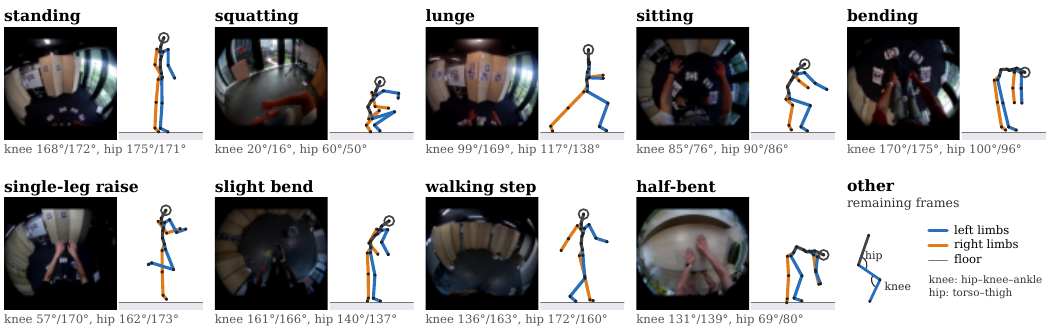}
\captionof{figure}{\textbf{The ten posture classes of the P-Label.} Each class is shown with an egocentric image (left camera) and the ground-truth skeleton in side view on the floor plane. The knee and hip angles (left/right) below each pair refer to the rules of \cref{tab:supp_rules}.}
\label{fig:supp_classes}
\vspace{1.0em}
}]
\appendix

This supplementary material is organised as follows.
\Cref{sec:supp_plabel} defines the ten posture classes of the P-Label, illustrated in \cref{fig:supp_classes}, reports every result per class and shows how the improvement is distributed over sequences, frames and postures.
\Cref{sec:supp_data} gives further details on \dataset.
\Cref{sec:supp_impl} lists the training and inference settings and the run time of every component.
\Cref{sec:supp_analysis} contains additional analyses: the comparison of Stage~I with EPFv2, the dependence between the regressor and the external evidence, the floor term and the EMHI protocol.
\Cref{sec:supp_quali} shows further qualitative results.
All errors are in cm and cm/s; all results are on the test splits with the settings of the main paper unless stated otherwise.

\section{P-Label: Ten Posture Classes}
\label{sec:supp_plabel}

\subsection{Definition}
\label{sec:supp_rules}
The P-Label assigns one of ten posture classes to every frame according to how far the body is folded at the knees and hips, as shown in \cref{fig:supp_classes}.
It is computed from the SMPL-X ground-truth joints alone, with the rules of \cref{tab:supp_rules}.
They use the \emph{knee} angle of each leg (hip--knee--ankle, $180^\circ$ = straight) and the \emph{hip} angle between the torso and each thigh, complemented by three normalised distances.
With the pelvis $\mathbf{p}$, the ankles $\mathbf{a}_l,\mathbf{a}_r$, the unit torso direction $\mathbf{t}$ (pelvis$\to$neck) and the leg length $L$ (hip--knee plus knee--ankle, median over the sequence),
\begin{align}
\text{reach} &= \|\mathbf{p}-\tfrac{1}{2}(\mathbf{a}_l+\mathbf{a}_r)\|\,/\,L, \\
\text{stance} &= \|\mathbf{a}_l-\mathbf{a}_r\|\,/\,L, \\
\text{feet\_dz} &= |(\mathbf{a}_l-\mathbf{a}_r)\cdot\mathbf{t}|\,/\,L .
\end{align}
Reach is small when the pelvis is close to the feet, stance is large when the feet are apart, and feet\_dz is large when one foot is lifted.
All quantities are angles or ratios, so the rules need no dataset-specific scale; the only additional input is the gravity direction, used for the sitting check below.
The five \emph{primary} classes are tested first and the four \emph{transition} classes only for the remaining frames; the labels are then smoothed by a 9-frame majority vote, and runs shorter than 9 frames are merged into the longer neighbouring run.

\paragraph{Gravity-aware sitting.}
Without gravity, a deep knee bend and a seated pose can have the same joint angles.
On \subB we therefore confirm sitting per run with the gravity direction of the SLAM floor frame: a run is kept as sitting only if the median thigh elevation is within $\pm25^\circ$ of horizontal, and is relabelled half-bent otherwise (308 of 319 candidate runs).
On \subA the seated desk recordings are genuine sitting, with the thighs horizontal and the feet on a footrest, and the rule-based label is kept.

\begin{table*}[t]
\centering
\footnotesize
\setlength{\tabcolsep}{4pt}
\begin{tabular}{llll}
\toprule
Group & Class & Rule (angles in degrees, distances over $L$) & Description \\
\midrule
\multirow{6}{*}{Primary} & standing & min knee $>145$ and min hip $>145$ & legs and trunk straight \\
& squatting & max knee $<100$, min knee $<75$, reach $<0.6$ & both knees deeply bent, pelvis near the feet \\
& lunge & one knee $<105$, other $>140$, stance $>0.8$, feet\_dz $<0.35$ & one leg bent forward, feet apart and level \\
& sitting & both hips $<125$, both knees $<135$, reach $0.45$--$1.0$ & hips and knees folded by about $90^\circ$ \\
& & + thigh elevation of the run within $\pm25^\circ$ (\subB) & thighs horizontal \\
& bending & min knee $>140$ and min hip $<130$ & straight legs, trunk tilted forward \\
\midrule
\multirow{5}{*}{Transition} & single-leg raise & max knee $>140$ and feet\_dz $>0.3$ & one foot lifted \\
& slight bend & min knee $\ge120$, min hip $\ge120$ & mild flexion, below the standing thresholds \\
& walking step & max knee $\ge145$ and min knee $<145$ & one leg straight, one bent \\
& half-bent & both knees in $[75,145]$ & both knees moderately bent \\
& other & remaining frames & mostly transitions \\
\bottomrule
\end{tabular}
\caption{\textbf{Rules of the ten posture classes.} Classes are tested from top to bottom and the first match is taken; the transition classes are tested only for frames that match no primary class.}
\label{tab:supp_rules}
\end{table*}

\paragraph{How the P-Label is used.}
The label has four roles in the paper.
(i)~\emph{Dataset analysis}: applying the same rules to EgoBody3M and EMHI gives the posture distributions of Tab.~1 of the main paper.
(ii)~\emph{Training}: the label is the target of the P-Label head and drives the posture weight controller, which draws training windows so that sitting and squatting frames reach a prescribed share (\cref{sec:supp_impl}).
(iii)~\emph{Evaluation}: every result can be reported per class, as done next.
(iv)~\emph{Corner-case discovery}: in Stage~I, a frame whose predicted P-Label conflicts with the posture of the regressed pose (upright vs.\ low) points to a case the model does not yet cover, and such frames can guide future data collection. These conflicts are rare (0.13\% of the test frames), but an error above 5\,cm is almost three times as likely on them (14\% vs.\ 5\%); the large errors come mainly from \subB.

\subsection{Results per Posture Class}
\label{sec:supp_posture_res}
\Cref{tab:supp_posture} reports the test error of the EPFv2 baseline, of Stage~I and of the full method for every posture class, with the number of frames and sequences in which the class occurs.

\begin{table*}[t]
\centering
\footnotesize
\setlength{\tabcolsep}{3.2pt}
\begin{tabular}{l|rr|cccc|cccc|cccc}
\toprule
& & & \multicolumn{4}{c|}{EPFv2$^*$} & \multicolumn{4}{c|}{Stage~I} & \multicolumn{4}{c}{\method} \\
\cmidrule(lr){4-7}\cmidrule(lr){8-11}\cmidrule(lr){12-15}
Posture & Frames & Seq. & MPJPE & PA & Leg & Foot & MPJPE & PA & Leg & Foot & MPJPE & PA & Leg & Foot \\
\midrule
\multicolumn{15}{l}{\emph{\subB test}} \\
standing & 48,394 & 81 & 2.58 & 1.81 & 2.58 & 4.48 & 2.56 & 1.80 & 2.56 & 4.41 & \textbf{2.38} & \textbf{1.65} & \textbf{2.41} & \textbf{4.06} \\
sitting & 366 & 11 & 4.94 & 3.40 & 6.30 & 10.00 & 4.46 & 2.89 & 5.93 & 9.42 & \textbf{3.62} & \textbf{2.44} & \textbf{4.71} & \textbf{6.55} \\
squatting & 928 & 3 & 5.72 & 4.27 & 7.28 & 13.00 & 5.44 & 3.67 & 7.74 & 12.81 & \textbf{3.89} & \textbf{2.95} & \textbf{6.51} & \textbf{6.80} \\
lunge & 204 & 2 & 8.12 & 6.65 & 10.13 & 21.64 & 7.21 & 5.81 & 9.91 & 18.48 & \textbf{7.15} & \textbf{5.75} & \textbf{9.90} & \textbf{18.10} \\
bending & 2,460 & 19 & 4.34 & 2.91 & 5.26 & 7.86 & 4.09 & 2.69 & 4.78 & 7.26 & \textbf{3.57} & \textbf{2.39} & \textbf{4.27} & \textbf{6.12} \\
single-leg raise & 203 & 7 & 3.23 & 2.54 & \textbf{3.35} & 6.99 & 3.47 & 2.68 & 3.75 & 7.29 & \textbf{3.04} & \textbf{2.31} & 3.43 & \textbf{6.40} \\
slight bend & 2,522 & 47 & 3.56 & 2.64 & 3.86 & 7.17 & 3.47 & 2.58 & 3.81 & 6.92 & \textbf{3.25} & \textbf{2.44} & \textbf{3.61} & \textbf{6.36} \\
walking step & 816 & 17 & 3.99 & 3.16 & 4.34 & 8.68 & 3.82 & 3.00 & 4.27 & 8.04 & \textbf{3.64} & \textbf{2.89} & \textbf{4.12} & \textbf{7.60} \\
half-bent & 30 & 4 & 4.59 & 3.19 & \textbf{4.22} & 12.45 & 4.54 & 2.94 & 4.55 & 12.31 & \textbf{3.88} & \textbf{2.18} & 4.35 & \textbf{9.20} \\
\emph{all} & 55,923 & 81 & 2.81 & 1.99 & 2.91 & 5.06 & 2.77 & 1.95 & 2.88 & 4.94 & \textbf{2.54} & \textbf{1.78} & \textbf{2.69} & \textbf{4.43} \\
\midrule
\multicolumn{15}{l}{\emph{\subA test}} \\
standing & 11,026 & 23 & 2.83 & 2.07 & 2.87 & 4.36 & 2.62 & 1.89 & 2.63 & 3.93 & \textbf{2.51} & \textbf{1.66} & \textbf{2.53} & \textbf{3.48} \\
sitting & 19,222 & 22 & 3.37 & 2.31 & 3.29 & 5.84 & 3.09 & 2.11 & 3.03 & 5.20 & \textbf{2.87} & \textbf{1.84} & \textbf{2.69} & \textbf{4.62} \\
squatting & 26 & 4 & 6.43 & 4.24 & 8.52 & 14.01 & 5.83 & 3.69 & 7.71 & 11.64 & \textbf{4.50} & \textbf{3.01} & \textbf{6.08} & \textbf{7.08} \\
bending & 2,741 & 21 & 3.41 & 2.22 & 3.50 & 5.16 & 3.12 & 2.03 & 3.21 & 4.49 & \textbf{2.90} & \textbf{1.78} & \textbf{2.99} & \textbf{3.72} \\
single-leg raise & 673 & 18 & 3.07 & 2.22 & 3.02 & 5.08 & 2.90 & 2.09 & \textbf{2.78} & 4.68 & \textbf{2.84} & \textbf{1.94} & 2.82 & \textbf{4.53} \\
slight bend & 7,556 & 23 & 3.13 & 2.18 & 3.12 & 5.03 & \textbf{2.87} & 2.02 & \textbf{2.87} & 4.52 & 3.06 & \textbf{1.84} & 3.24 & \textbf{4.47} \\
walking step & 3,671 & 23 & 2.91 & 1.97 & 2.87 & 4.03 & 2.76 & 1.88 & \textbf{2.69} & 3.84 & \textbf{2.75} & \textbf{1.75} & 2.75 & \textbf{3.79} \\
half-bent & 56 & 5 & 4.17 & 3.08 & 5.27 & 8.33 & 3.67 & 2.84 & 4.37 & 6.87 & \textbf{3.49} & \textbf{2.48} & \textbf{4.06} & \textbf{6.46} \\
\emph{all} & 44,971 & 23 & 3.16 & 2.20 & 3.14 & 5.15 & 2.91 & 2.02 & 2.89 & 4.62 & \textbf{2.81} & \textbf{1.79} & \textbf{2.77} & \textbf{4.20} \\
\bottomrule
\end{tabular}
\caption{\textbf{Test results per posture class} (MPJPE, PA-MPJPE and the MPJPE of the leg and foot joints, in cm). Frames are the evaluation frames at 10\,fps; Seq.\ is the number of test sequences in which the class occurs. Classes without test frames on a rig are omitted. $^*$Retrained on the \dataset training split.}
\label{tab:supp_posture}
\end{table*}

\paragraph{Folded postures gain the most.}
On \subB the full method lowers the MPJPE of standing frames by 0.18\,cm with respect to Stage~I, of bending by 0.52\,cm, of sitting by 0.84\,cm and of squatting by 1.55\,cm; the foot error of squatting falls from 12.81 to 6.80\,cm.
With respect to EPFv2 the MPJPE is lower in every class on both rigs.
EPFv2 keeps the lowest leg error in two rare classes of \subB (single-leg raise and half-bent, 203 and 30 test frames), where Stage~I is behind it and Stage~II recovers most but not all of the gap.
On \subA, sitting covers 43\% of the test frames and improves by 0.22\,cm.

\begin{figure}[t]
  \centering
  \includegraphics[width=\linewidth]{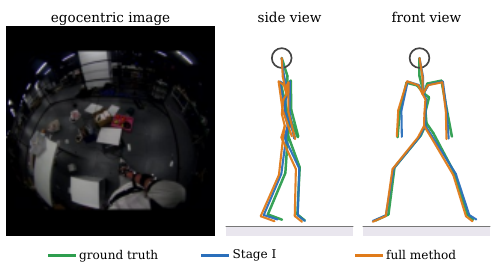}
  \caption{\textbf{Failure case: slight bend on \subA.} Stage~II improves the articulation (PA-MPJPE 2.15 $\to$ 1.94\,cm) but moves the whole body 3.8\,cm away from the ground truth (1.7\,cm for Stage~I), so the MPJPE rises from 2.78 to 4.28\,cm.}
  \label{fig:supp_fail_slight}
\end{figure}

\paragraph{Failure case.}
One class gets worse: slight bend on \subA rises from 2.87 to 3.06\,cm although its PA-MPJPE falls from 2.02 to 1.84\,cm, \ie the articulation improves while the body as a whole is displaced.
Over these frames the mean rigid offset to the ground truth grows from 1.68 to 2.19\,cm, and the pelvis and the hips lose the most (0.5--0.6\,cm).
\Cref{fig:supp_fail_slight} shows an example.

\subsection{Distribution of the Improvement}
\label{sec:supp_distribution}
The average improvement of Stage~II is small in absolute terms (0.23\,cm on \subB, 0.10\,cm on \subA), so we show how it is distributed.

\begin{figure*}[t]
\centering
\includegraphics[width=0.9\textwidth]{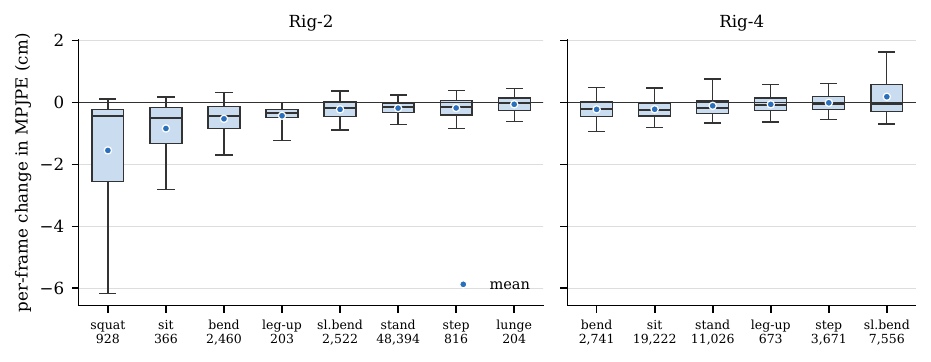}
\caption{\textbf{Per-frame change in MPJPE by posture class} (Stage~I $\to$ \method, test; classes with at least 200 test frames, with the frame count below each class). Boxes span the quartiles, whiskers the 5th to 95th percentile, and the dot is the mean. Classes are sorted by mean change.}
\label{fig:supp_posture_gain}
\end{figure*}

\paragraph{Over sequences.}
The improvement is not carried by a few sequences: 78 of 81 \subB test sequences and 18 of 23 \subA test sequences improve, with a median change in MPJPE of $-0.17$ and $-0.16$\,cm.
The largest improvement is 1.83 and 0.44\,cm and the largest degradation 0.34 and 0.40\,cm.

\paragraph{Over the Stage~I error.}
Sorting the frames by their Stage~I error, the decile with the largest error improves the most (7.65 to 6.95\,cm on \subB, 5.61 to 5.24\,cm on \subA), while the most accurate decile hardly changes (1.11 to 1.06\,cm and 1.53 to 1.53\,cm).
The repair therefore acts on the tail of the error distribution and leaves accurate frames alone.

\paragraph{Over postures.}
\Cref{fig:supp_posture_gain} shows the per-frame change for every class.
On \subB the distribution moves away from zero as the body folds: for squatting, a quarter of the frames improve by more than 2.5\,cm.
On \subA the changes are smaller and more uniform across classes, because the floor term is reduced to its penetration part there.

\begin{figure}[t]
\centering
\includegraphics[width=\linewidth]{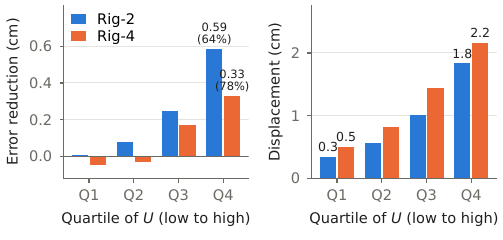}
\caption{\textbf{Where the repair acts, by quartile of the Stage~I uncertainty $U$} (test). Left: reduction of the mean joint error, with the share of the total reduction for the highest quartile. Right: mean displacement of the joints by Stage~II.}
\label{fig:supp_ugain}
\end{figure}

\paragraph{Over the uncertainty.}
Finally, the repair is concentrated on the joints where Stage~I is uncertain and leaves the confident joints almost untouched.
\Cref{fig:supp_ugain} splits the joints into quartiles of the Stage~I uncertainty $U$.
The right panel shows that Stage~II mainly moves the high-$U$ joints: those of the highest quartile are displaced by 1.8 and 2.2\,cm on average (\subB and \subA), against 0.3 and 0.5\,cm for the lowest quartile.
The left panel shows that these changes pay off: the highest quartile receives 64\% of the total error reduction on \subB (5.62 to 5.03\,cm) and 78\% on \subA (4.64 to 4.31\,cm).
On \subA the two lowest quartiles become slightly worse ($+0.05$ and $+0.03$\,cm).
These are trunk joints, and the loss is a rigid shift of the whole body rather than a worse pose: after removing the per-frame mean offset, their error falls by 0.08 and 0.18\,cm; the shift is concentrated in the slight-bend frames (\cref{fig:supp_fail_slight}).

\FloatBarrier
\section{Dataset Details}
\label{sec:supp_data}

\subsection{Recording Rigs}
Both rigs record fisheye video at $2592{\times}1944$ and 30\,fps together with a 300\,Hz IMU, and the same visual--inertial SLAM provides the device trajectory, which is then processed into the zero-floor SLAM (\cref{sec:supp_zerofloor}).
\subB is an eye-level headset with two downward-tilted fisheye cameras, used as FL and FR.
\subA is a top-mounted rig with four fisheye cameras: two top cameras, used as FL and FR, and two side cameras (L and R).
The cameras used in this paper are calibrated with the double-sphere model, which covers about $190^\circ$ horizontally and $130^\circ$ vertically on both rigs.

\subsection{Ground Truth}
\paragraph{\subB: markerless multi-view capture.}
The wearer is recorded by six synchronised third-person cameras.
SMPL-X is fitted to the multi-view images and aligned to the headset through a calibration cube and the SLAM trajectory.
Human annotators then checked the projected body frame by frame for most of the recordings, and only the frames they accepted are kept as ground truth.

\paragraph{\subA: optical motion capture.}
The wearer is recorded by an optical motion-capture system at 120\,fps.
Reflective markers on the body give a full-body skeleton, to which SMPL-X is fitted, and a marker cluster fixed to the rig gives the pose of the device in the same frame.

\paragraph{Synchronisation and calibration.}
On both rigs the egocentric cameras and the capture system are time-synchronised by a shared hardware trigger.
Intrinsics and extrinsics of every camera are calibrated per device and are part of the dataset.
Accurate calibration is essential here, because both the re-projection loss of Stage~I and the 2D guidance of Stage~II compare projected joints with image evidence.
EMHI, in contrast, does not provide camera intrinsics, so we have to estimate them from the data before these terms can be computed (\cref{sec:supp_public}); \cref{tab:supp_datasets} compares the annotations of the datasets.

\subsection{Zero-Floor SLAM}
\label{sec:supp_zerofloor}
For both rigs the SLAM trajectory is expressed in a floor frame whose $z$ axis is the SLAM gravity direction and whose origin lies on the floor.
On \subB the floor height is solved from visual floor points, with a manual correction where needed.
On \subA the floor of the motion-capture world is transferred to the SLAM frame through the per-sequence alignment.
On both rigs the SLAM gravity agrees with an independent vertical to within $0.5^\circ$ (median $0.4^\circ$ against the fitted floor normal on \subB and $0.2^\circ$ against the motion-capture vertical on \subA).

\begin{figure}[H]
  \centering
  \includegraphics[width=\linewidth]{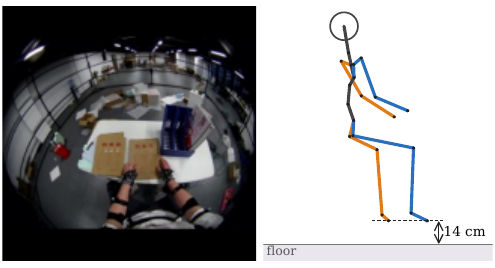}
  \caption{\textbf{Seated frame on \subA.} Egocentric image and ground-truth skeleton in the floor frame (side view). The feet rest 14\,cm above the floor, the median over the seated test frames.}
  \label{fig:supp_footrest}
\end{figure}

\paragraph{Footrest on \subA.}
During the seated recordings of \subA the feet rest on a footrest.
The lowest ground-truth foot joint is 14.3\,cm above the floor during sitting (median; \cref{fig:supp_footrest}), and 95\% of the sitting frames lie outside the tolerance band of the floor term, whereas standing and bending frames lie 2--5\,cm above the floor as on \subB.
In practice this choice is made per rig rather than per frame: \subA uses only the penetration part of the floor term in all its sequences (\cref{sec:supp_floor}).

\subsection{Statistics}
\paragraph{Size and protocol.}
\dataset contains 1,004 sequences, 2.89\,M frames and 26.8 hours: 775 sequences on \subB and 229 on \subA.
\subB sequences are short (about 68\,s on average) and consist mostly of standing activities and bending; \subA sequences are longer (49--319\,s, median 189\,s) and consist mostly of seated desk work.
Sequences are randomly split per recording batch into train / validation / test, so that no sequence is shared between splits: 801 / 99 / 104 in total, 618 / 76 / 81 on \subB and 183 / 23 / 23 on \subA.
All hyper-parameters are selected on the validation splits.
The frame counts of Tab.~1 of the main paper are at the native 30\,fps.
For training and evaluation all models down-sample the video to every third frame (10\,fps), so the test splits contain 55,923 (\subB) and 44,971 (\subA) evaluation frames, and all velocity errors are computed between consecutive evaluation frames, 0.1\,s apart, and reported per second.

\begin{table}[t]
\centering
\footnotesize
\setlength{\tabcolsep}{2.6pt}
\resizebox{\linewidth}{!}{%
\begin{tabular}{lcccccc}
\toprule
Dataset & Real & Cameras & Body GT & Calib. & Head pose & Floor \\
\midrule
UnrealEgo & \xmark & stereo fisheye & synthetic & \cmark & -- & -- \\
EgoBody3M & \cmark & 4$\times$ mono & 26 joints & \xmark & mocap & \cmark \\
EMHI & \cmark & stereo mono & SMPL & extr.\ only & device & \xmark \\
\dataset (ours) & \cmark & 2 / 4 fisheye & SMPL-X & \cmark & device & \cmark \\
\bottomrule
\end{tabular}}
\caption{\textbf{Annotations of egocentric full-body datasets}, as found in the public downloads. Calib.: camera intrinsics and extrinsics. Head pose: source of the per-frame headset pose, an external motion-capture system or the tracking of the device itself. Floor: whether the floor height is available in the frame of the head pose.}
\label{tab:supp_datasets}
\end{table}

\FloatBarrier
\section{Training and Implementation Details}
\label{sec:supp_impl}

\subsection{Stage I}
\paragraph{Architecture.}
The encoder is a ViT-B/16 initialised from ImageNet-21k weights, with $256{\times}256$ inputs and a drop-path rate of 0.1.
The decoder has one coarse layer and two inner-refine layers of width 256 with 8 heads and a feed-forward width of 1024.
Stage~I has 90.8\,M parameters, of which 85.8\,M are in the encoder.

\paragraph{Training.}
Windows have $T{=}16$ frames with a step of three video frames (10\,fps).
We use AdamW with a learning rate of $10^{-5}$ (scaled by 0.1 for the encoder), a weight decay of 0.05, a warm-up of 100 steps, gradient clipping at 1 and mixed precision.
Images are converted to grey-scale with a probability of 0.3.
The final model is trained with a batch of 8 windows for 48k optimisation steps; it is initialised from a model trained on earlier batches of the data.
The training set consists of the training splits of \subB and \subA.

\paragraph{Loss weights.}
In Eq.~(2) of the main paper we use $\lambda_{\mathrm{rot}}{=}2$, $\lambda_{\mathrm{2D}}{=}100$ (on image coordinates normalised to $[0,1]$), $\lambda_{\mathrm{acc}}{=}0.1$ and $\lambda_{\mathrm{label}}{=}10$; the Student-$t$ likelihood has $\nu{=}3$ degrees of freedom.
The cross-entropy of the P-Label is weighted per class by the inverse class frequency to the power 0.5, clipped to $[0.2,5]$.

\paragraph{Posture weight controller.}
Windows are drawn with replacement in rounds of 96,000 (12k steps).
The window weights are obtained by iterative proportional fitting so that two marginals hold at once: a fixed share for every data source, and a raised share of the sampled frames labelled sitting or squatting.
A window is repeated at most 20 times per round.
We raise these two classes because they are the most deeply folded postures.

\subsection{2D Detector}
\label{sec:supp_detector}
The detector is a separate ViT-B/16 with the same architecture as the Stage~I encoder, followed by a heatmap head (87.4\,M parameters); its training target is the 2D joint locations in each view, and it is run per view and per frame, without temporal or 3D branches.
The heatmap target is a Gaussian with a standard deviation of one feature cell, read out by soft-argmax; an in-view classifier predicts whether each joint projects inside the image.
It is trained for 129k steps in total with a batch of 64 images (learning rates of up to $2\cdot10^{-4}$ for the head and $5\cdot10^{-6}$ for the encoder, weight decay 0.01), with loss weights of 0.25 on the heatmap and 0.2 on the in-view classifier.
On the test splits its mean error is 2.5\,px on \subB and 1.8\,px on \subA at $256{\times}256$.

\subsection{Flow-Matching Prior}
The prior is a 4-layer transformer of width 256 with 4 heads, a feed-forward width of 1024 and a dropout of 0.1 (4.6\,M parameters).
It is trained for 59k steps in total with a batch of 64 windows, a learning rate of $5\cdot10^{-5}$, a weight decay of 0.01, gradient clipping at 1 and an exponential moving average of the weights with decay 0.999.
Its training pairs are the ground-truth rotations and the frozen Stage~I outputs of the training split.

\subsection{Inference Settings}
\Cref{tab:supp_hparams} lists all inference settings.
The guidance scale $s$ is tied to the accuracy of the detector and was selected on the \dataset validation splits among $\{1,3,10,30\}$; the keep weight among $\{0.1,0.3\}$.
The last term of Eq.~(10) of the main paper keeps the result close to the sample as a soft penalty with scale $r$ rather than a hard bound; with $r{=}5$\,cm the refinement moves a joint by a few millimetres on average.

\begin{table}[t]
\centering
\footnotesize
\setlength{\tabcolsep}{4pt}
\resizebox{\linewidth}{!}{%
\begin{tabular}{ll}
\toprule
Component & Setting \\
\midrule
Window & $T{=}16$ frames at 10\,fps; each frame scored once \\
Inversion / sampling & $\tau{=}0.25$, 5 Euler steps each, $K{=}10$ passes (100 evaluations) \\
Guidance & $s{=}10$ (\dataset), $s{=}30$ (EMHI); gradient clipped to unit RMS \\
Visual term & $\rho(r)=r^2/(1+r^2)$, $\sigma{=}5$\,px \\
Keep term & $\lambda{=}0.1$, $\ell{=}2.5$\,cm \\
Anchor fit & 20 Adam steps per window, $\|\delta\|\le3$\,cm \\
Floor term & $w_f{=}3$, band $[-3,8]$\,cm (\subB), penetration only (\subA) \\
& pseudo-Huber scale 3\,cm, soft-minimum temperature 2\,cm \\
Refinement & Adam, 100 steps, learning rate $10^{-3}$, $r{=}5$\,cm \\
\quad acceleration & $w_a{=}0.3$, pseudo-Huber scale 2\,cm \\
\quad foot lock (optional) & $w_l{=}1$, scale 2\,cm, contact $\mathrm{sigmoid}((8\,\mathrm{cm}-z)/1.5\,\mathrm{cm})$ \\
\bottomrule
\end{tabular}}
\caption{\textbf{Inference settings.}}
\label{tab:supp_hparams}
\end{table}

\subsection{Run Time}
\Cref{tab:supp_runtime} gives the size and the run time of every component on one RTX PRO 5000 GPU with mixed precision.
One window covers 1.6\,s of video.
Stage~I, the detector and the guided sampling together take about 80\,ms per window; the floor term adds 9\,ms and the post-sampling refinement 40--44\,ms, so the complete chain takes about 0.13\,s per 1.6\,s of video in a non-overlapping, offline setting.
The speed quoted in the main paper (44 frames per second) is that of our sliding-window implementation, which processes overlapping windows with a stride of four frames, reads the images in a single thread and excludes the refinement.

\begin{table}[t]
\centering
\footnotesize
\setlength{\tabcolsep}{4pt}
\begin{tabular}{l r r}
\toprule
Component & Parameters & Time per window \\
\midrule
Stage~I (16 frames, batch 1) & 90.8\,M & 28\,ms \\
2D detector (16 frames, 4 views) & 87.4\,M & 26\,ms \\
Guided sampling (100 evaluations) & 4.6\,M & 26\,ms \\
\quad + floor term & -- & + 9\,ms \\
Post-sampling refinement (100 steps) & -- & 40--44\,ms \\
\midrule
Total & 182.8\,M & 129--133\,ms \\
\bottomrule
\end{tabular}
\caption{\textbf{Model size and run time} on one RTX PRO 5000 GPU. The repair is measured with a batch of 16 windows on the test splits (3,710 and 2,821 windows); the detector time is estimated from its per-image forward time.}
\label{tab:supp_runtime}
\end{table}

\paragraph{Precision of the velocity error.}
The main paper rounds MPJVE to 0.1\,cm/s. With two decimals, the values of its Tab.~2 are 9.02 / 8.50 / 8.49 / 7.48\,cm/s on \subB and 10.52 / 9.38 / 9.38 / 8.60\,cm/s on \subA (Stage~I / + 2D keypoint guidance / + zero-floor SLAM guidance / + refinement), and 9.12 / 11.01\,cm/s for EPFv2.

\FloatBarrier
\section{Additional Analyses}
\label{sec:supp_analysis}

\subsection{Stage~I against EPFv2}
\label{sec:supp_significance}
The difference between EPFv2 and Stage~I is the P-Label head and the posture-aware resampling.
On \subA, Stage~I is better on every one of the 23 test sequences ($-0.25$\,cm; Wilcoxon signed-rank test over sequences, $p{=}2\cdot10^{-7}$).
On \subB the average difference is small and not significant over sequences ($-0.04$\,cm, 42 of 81 sequences improve, $p{=}0.28$): standing, which makes up 87\% of the frames, is unchanged (2.58 against 2.56\,cm), and the gain is confined to the folded classes (\cref{tab:supp_posture}: sitting $-0.48$\,cm, lunge $-0.91$\,cm, squatting $-0.28$\,cm, bending $-0.25$\,cm).
This is the intended effect of the resampling: it leaves the frequent posture unchanged and improves the folded ones.

\subsection{Does the Detector Fail Where the Regressor Fails?}
\label{sec:supp_independence}
The detector takes the same images as Stage~I but is trained for a different target, the 2D joint locations in each view. Because the input is shared, the two networks could still fail on the same frames.
We measure this directly.
For every joint, view and frame in which the detector reports the joint in view, we compute two errors in the image plane, in pixels at $256{\times}256$: the detector error, and the error of the Stage~I joint projected into the same view (both against the projected ground truth).

\begin{table}[t]
\centering
\footnotesize
\setlength{\tabcolsep}{3pt}
\begin{tabular}{ll cc c c}
\toprule
& & \multicolumn{2}{c}{Mean error (px)} & & Detector \\
\cmidrule(lr){3-4}
Rig & Subset & Stage~I & Detector & $\rho$ & better \\
\midrule
\multirow{7}{*}{\subB} & all & 2.64 & 2.54 & 0.47 & 80\% \\
& upper body & 3.25 & 2.98 & 0.29 & 88\% \\
& lower body & 2.22 & 2.24 & 0.52 & 69\% \\
& standing & 2.39 & 2.33 & 0.45 & 87\% \\
& sitting & 4.12 & 3.79 & 0.36 & 82\% \\
& bending & 4.68 & 3.72 & 0.29 & 89\% \\
& squatting & 6.42 & 6.17 & 0.60 & 53\% \\
\midrule
\multirow{6}{*}{\subA} & all & 3.21 & 1.73 & 0.34 & 96\% \\
& upper body & 3.97 & 1.52 & 0.27 & 99\% \\
& lower body & 2.76 & 1.86 & 0.45 & 87\% \\
& standing & 2.90 & 1.52 & 0.33 & 98\% \\
& sitting & 3.64 & 1.99 & 0.29 & 95\% \\
& bending & 3.76 & 1.90 & 0.35 & 99\% \\
\bottomrule
\end{tabular}
\caption{\textbf{Stage~I error and detector error in the image plane} (test; 1.35\,M observations on \subB and 1.00\,M on \subA). $\rho$: Spearman correlation between the two errors. Detector better: among the observations with a Stage~I error above 10\,px (2.1\% and 1.8\% of all observations), the share in which the detector is more accurate than Stage~I. Means are over the observations that the detector reports in view, so they differ slightly from the overall detector error given in \cref{sec:supp_detector}.}
\label{tab:supp_dependence}
\end{table}

\paragraph{The errors are correlated, but the detector is usually more accurate where the regressor fails.}
\Cref{tab:supp_dependence} shows that the two errors are moderately correlated (Spearman 0.47 on \subB, 0.34 on \subA), because both networks degrade under occlusion and distortion.
Where it matters, however, their errors differ: when Stage~I is off by more than 10\,px, the detector is the more accurate of the two in 80\% of the cases on \subB and in 96\% on \subA.

\paragraph{Where the two fail together.}
The exception is squatting on \subB: the correlation rises to 0.60 and the detector is the more accurate of the two in only 53\% of the cases in which the regressor fails, because the folded legs hide the feet from both networks.
This is the case in which the floor term, which does not depend on the images, provides most of the gain (\cref{sec:supp_floor}).

\subsection{Where the Floor Term Acts}
\label{sec:supp_floor}
The zero-floor SLAM guidance changes the average error little ($-0.03$\,cm on \subB, none on \subA).
\Cref{tab:supp_floor} shows why: it is a correction for folded postures, and these are rare.

\begin{table}[t]
\centering
\footnotesize
\setlength{\tabcolsep}{3pt}
\begin{tabular}{l cccc}
\toprule
& Stand & Sit & Squat & Bend \\
\midrule
\multicolumn{5}{l}{\emph{\subB test} (48,394 / 366 / 928 / 2,460 frames)} \\
Stage~I & 2.56 & 4.46 & 5.44 & 4.09 \\
+ 2D keypoint guidance & 2.43 & 4.28 & 5.32 & 3.73 \\
+ zero-floor SLAM guidance & 2.43 & 3.75 & 3.95 & 3.69 \\
+ refinement (\method) & \textbf{2.38} & \textbf{3.62} & \textbf{3.89} & \textbf{3.57} \\
\midrule
\multicolumn{5}{l}{\emph{\subA test} (11,026 / 19,222 / 26 / 2,741 frames)} \\
Stage~I & 2.62 & 3.09 & 5.83 & 3.12 \\
+ 2D keypoint guidance & 2.53 & 2.96 & 5.79 & 2.93 \\
+ zero-floor SLAM guidance (pen.) & 2.53 & 2.96 & 4.76 & 2.93 \\
+ refinement (\method) & \textbf{2.51} & \textbf{2.87} & \textbf{4.50} & \textbf{2.90} \\
\bottomrule
\end{tabular}
\caption{\textbf{Contribution of every component per posture} (test MPJPE in cm).}
\label{tab:supp_floor}
\end{table}

\begin{figure}[H]
  \centering
  \includegraphics[width=\linewidth]{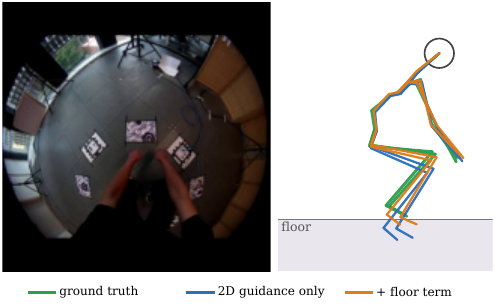}
  \caption{\textbf{Effect of the floor term on a sitting frame} (\subB test; side view in the floor frame, before the refinement). With the 2D keypoint guidance alone the feet end 12\,cm below the floor; the floor term brings them back to within 3\,cm of it and lowers the MPJPE of this frame from 4.9 to 2.8\,cm.}
  \label{fig:supp_floor_example}
\end{figure}

\paragraph{The floor term corrects folded legs.}
On \subB the floor term leaves standing unchanged (below 0.01\,cm) and lowers the squatting error from 5.32 to 3.95\,cm ($-26\%$) and the sitting error from 4.28 to 3.75\,cm ($-12\%$).
The two guidance terms are complementary: the 2D keypoint guidance helps most on bending ($-0.37$\,cm) and least on squatting ($-0.12$\,cm), where the detector fails together with the regressor (\cref{sec:supp_independence}); the floor term does the opposite.
The more the body folds, the less the images constrain it and the more the floor matters. \Cref{fig:supp_floor_example} shows an example.

\paragraph{On \subA the contact assumption does not hold.}
With the feet on a footrest, 95\% of the sitting frames of \subA violate the assumption that the lowest foot touches the floor.
With the full tolerance band the sitting error rises from 2.87 to 3.21\,cm; with the penetration part alone the term is neutral on sitting and still lowers the squatting error from 5.79 to 4.76\,cm (26 frames).

\paragraph{Reading Tab.~5 of the main paper.}
All rows of that table include the refinement, whereas the rows of Tab.~2 are cumulative.
The effect of the floor term is therefore the difference between its 2D-KP + Keep row (2.57\,cm) and its last row (all terms, 2.54\,cm) on \subB; the 2.60\,cm of Tab.~2 is the value before the refinement.

\begin{figure*}[t]
  \centering
  \includegraphics[width=0.99\textwidth]{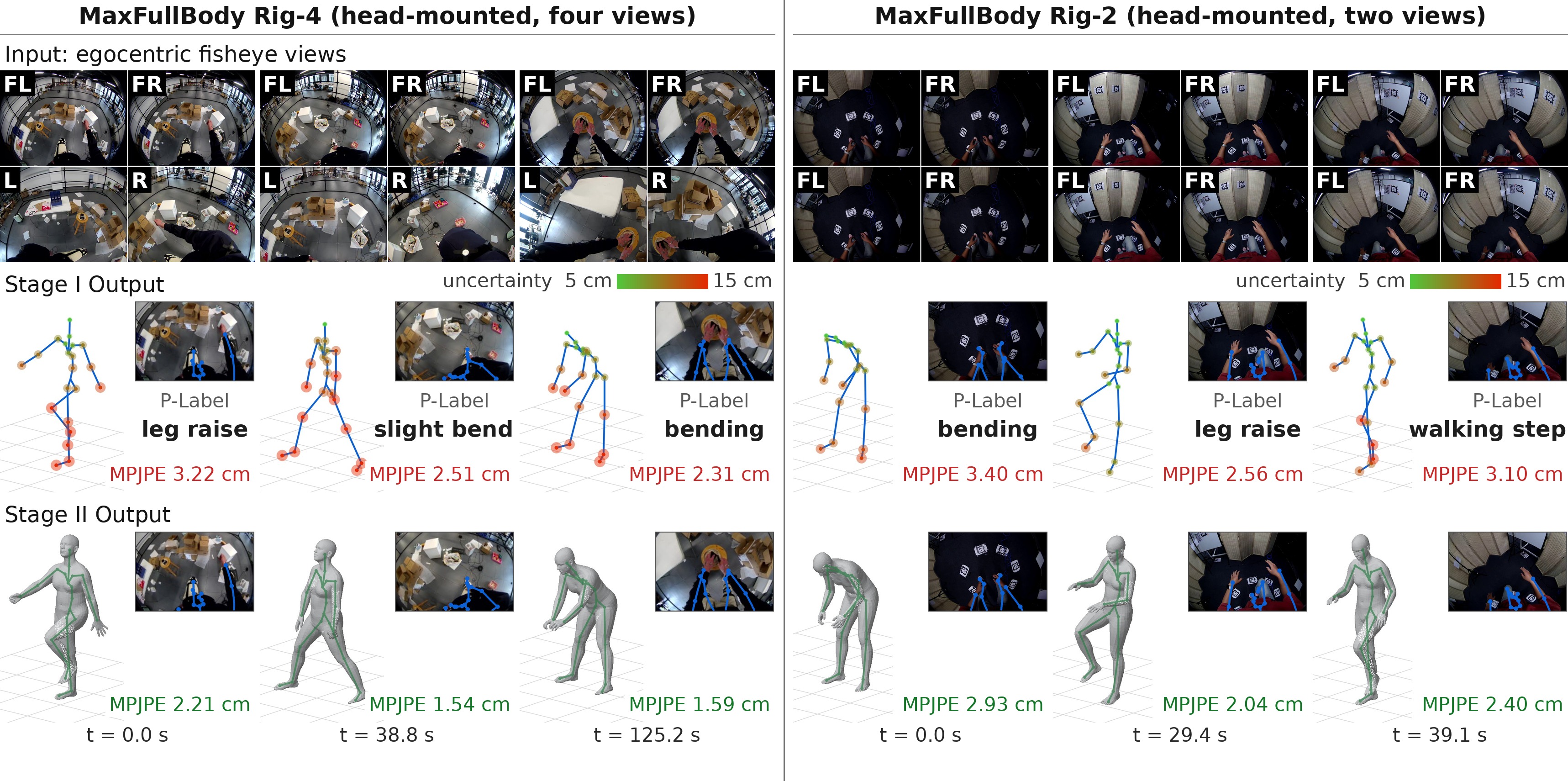}\\[4pt]
  \includegraphics[width=0.99\textwidth]{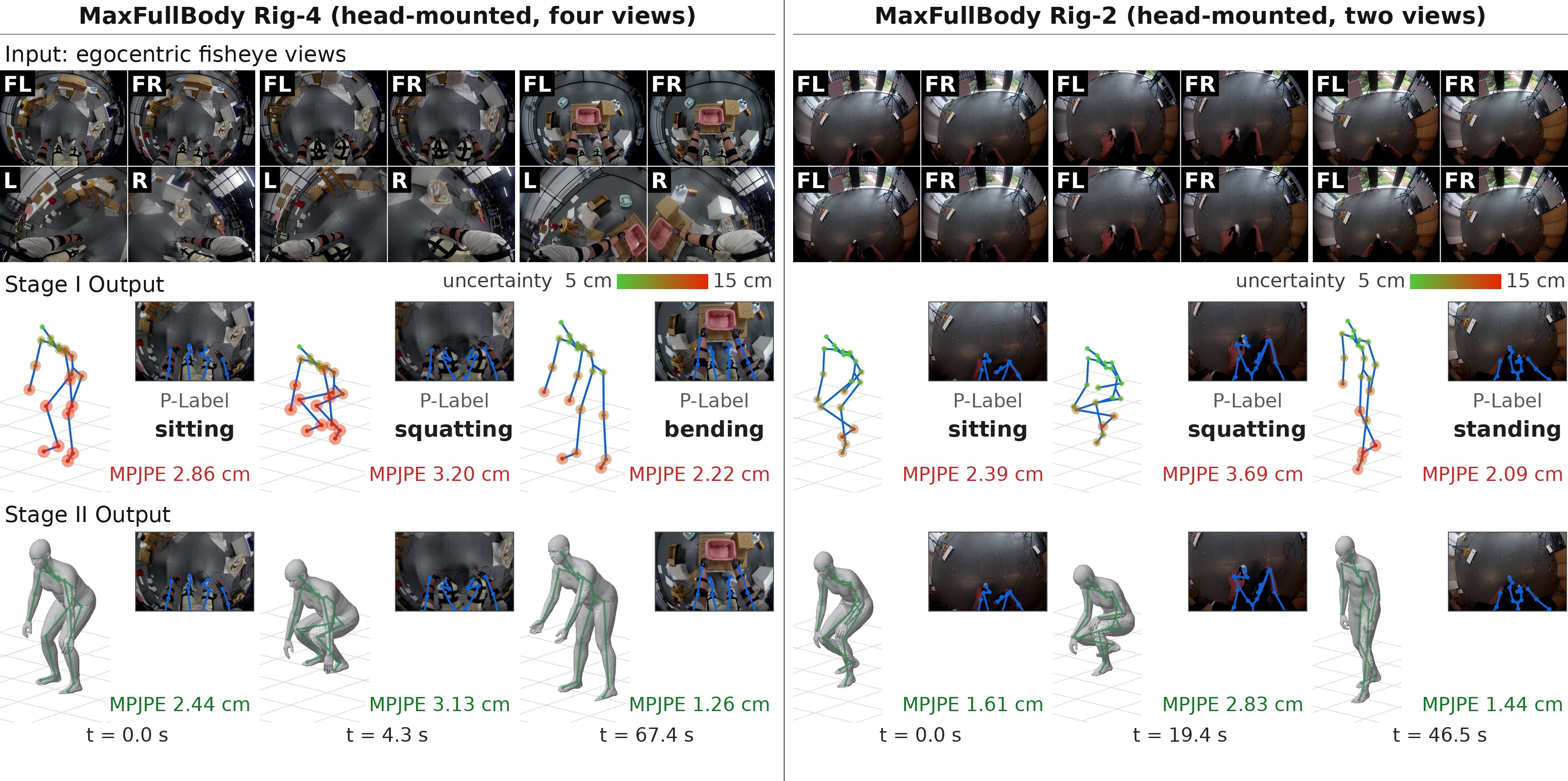}
  \caption{\textbf{Further qualitative results on unseen test sequences}, in the layout of Fig.~1 of the main paper. Top: posture classes not shown there (single-leg raise, slight bend, walking step). Bottom: folded postures (sitting, squatting).}
  \label{fig:supp_qual}
\end{figure*}

\subsection{EMHI Protocol}
\label{sec:supp_public}
\paragraph{Data preparation.}
EMHI provides 880 sequences with SMPL ground truth, per-frame camera extrinsics and the headset tracking, but no camera intrinsics.
We fit double-sphere intrinsics per sequence from the published 2D joints (median residual 1.2--1.4\,px) and exclude three sequences with a residual above 5\,px; SMPL is converted to SMPL-X through the mesh.
Stage~I, the detector and the prior are trained on EMHI alone from an ImageNet-21k initialisation, without posture resampling.
EMHI has no floor height, so the floor term is not used; the detector reaches 3.7\,px, and we use $s{=}30$.

\paragraph{Split.}
The official protocols evaluate unseen subjects (P1) and unseen subjects and actions (P2), but the public download contains neither subject and action identities nor the split lists.
We split the 877 usable sequences at random by sequence with the official proportions: 555 for training, 60 for validation, 141 for T1 and 121 for T2.
T1 and T2 are thus two random samples of the same distribution; neither is harder by construction, and the lower error on T2 (2.77 against 3.01\,cm) reflects the sequences that fell into each set, not generalisation to unseen actions.

\section{Qualitative Results}
\label{sec:supp_quali}
\Cref{fig:supp_qual} shows four further test sequences, two per rig, in the layout of Fig.~1 of the main paper: posture classes that Fig.~1 does not show (single-leg raise, slight bend, walking step) and the folded postures, sitting and squatting, on both rigs.

\end{document}